\documentclass[conference]{IEEEtran}
\usepackage{times}

\usepackage[numbers,sort&compress]{natbib}
\usepackage{multicol}
\usepackage[bookmarks=true,hidelinks]{hyperref}
\usepackage{graphicx}
\usepackage{amsmath,amssymb}
\usepackage{booktabs}
\usepackage{placeins}
\usepackage{url}
\newcommand{\tablenote}[1]{%
  \par\vspace{3pt}%
  \begin{minipage}{\linewidth}\footnotesize\raggedright
    #1\par
  \end{minipage}%
}

\makeatletter
\def\@IEEEtablecaptionsepspace{\vskip -2pt\relax}
\makeatother
\newcommand{\teaserskip}{-10pt}

\input{figures/teaser}

\begin{document}

\title{SHADOW: Steering Generalist Humanoid Control through Terrain and Contact Gradients}

\hypersetup{pdfauthor={Haitong He, Hairuo Wei, Zikang Zhu, Xinrong Yang, Yuxuan Nai, Yangsheng Ye, Qun Wang, Kecheng Qin, Zike Yan, Zhongyu Li}}
\author{%
  \IEEEauthorblockN{Haitong He\textsuperscript{1,2,4,5}, Hairuo Wei\textsuperscript{1,2,4,5},
    Zikang Zhu\textsuperscript{1,3,4,5}, Xinrong Yang\textsuperscript{1,2}, Yuxuan Nai\textsuperscript{1,4,5},\\
    Yangsheng Ye\textsuperscript{4,5}, Qun Wang\textsuperscript{4}, Kecheng Qin\textsuperscript{1,2},
    Zike Yan\textsuperscript{1,2}, Zhongyu Li\textsuperscript{1,2}}
  \IEEEauthorblockA{\small
    \textsuperscript{1}\,Hong Kong Embodied AI Lab\hspace{0.8em}%
    \textsuperscript{2}\,The Chinese University of Hong Kong\hspace{0.8em}%
    \textsuperscript{3}\,Wuhan University\hspace{0.8em}%
    \textsuperscript{4}\,SEER Robotics\hspace{0.8em}%
    \textsuperscript{5}\,Open Something}}

\maketitle

\begin{abstract}
\setlength{\parskip}{0pt}%
Imitating human motion helps humanoid robots learn a wide range of whole-body skills. Most reference motions are
recorded on flat ground. To follow them on stairs and other uneven terrain, a robot must adjust where and when it
places its feet. We hypothesize that gradients based on terrain geometry and foot contact help the robot make these
adjustments. We present SHADOW, a single controller trained through a terrain-grounded differentiable world model
using the original flat-ground references on independently sampled terrains. A planar foothold gradient guides the feet away from stair
edges. At each step of a model rollout, we use forward kinematics to compute terrain geometry from the predicted
pose. This preserves the link gradient from contact rewards back to earlier actions. A contact head estimates the
probability that each foot is bearing load, giving the gait rewards a smooth signal. Training continues after falls,
and a dense stand-up recovery cost helps the robot learn to get back up.

With the model fixed, blocking the link gradient reduced the cosine similarity between predicted and simulated changes
in gait reward from 0.48 to 0.12 over 16 steps. In a separate training comparison among height-map teachers, the
teacher trained without this gradient had the lowest tracking success (84.3\,\%, against 88.0\,\% or more for the
other variants). Our controller was trained using 44
flat-ground reference clips. Compared with P-BFM, it reduces root-relative MPJPE by 29\,\% across seven terrain
families on LaFAN. During stair descent, whole-sole support on steps across height changes rises from 55.2\,\% to
78.3\,\% across LaFAN and BONES-SEED. On LaFAN, five-second push recovery rises from 40.2\,\% to 66.4\,\%, with a lead
of 31.8 percentage points under actuator randomization. The controller succeeds in 98.1\,\% of 77{,}098 tracking
trials covering 9{,}016 held-out BONES-SEED clips. A depth-image student runs on a physical Unitree G1, using onboard
depth to sense the terrain as it walks, rolls, and flips.
\end{abstract}

\IEEEpeerreviewmaketitle
\section{Introduction}
\label{sec:intro}

Deploying humanoid robots in real human environments requires controllers that can both execute diverse whole-body
skills and reliably traverse complex terrain. Physics-based whole-body
motion tracking learns these skills by imitating human reference motions~\cite{deepmimic,beyondmimic,sonic}. To bring
these skills into real environments, controllers must use environmental perception to adapt to local terrain.
However, most existing reference motions are recorded on flat ground, and achieving both \textbf{generalization across
terrains} and \textbf{accurate, robust tracking} on complex terrain remains challenging.

Existing methods extend motion tracking to complex terrain in two ways. The first pairs reference motions with
specific terrains~\cite{deepwholebody,dynamimic,adabfm} or synthesizes terrain-adapted
references~\cite{perceptivebfm,mgmt,php}. The second uses model-free reinforcement learning to learn terrain adaptation
directly in the policy from unpaired flat-ground references. Each falls short on one of the two goals. The
former is limited to pre-built motion--terrain pairs, hindering generalization to unseen terrain. The latter,
exemplified by P-BFM~\cite{pbfm}, avoids terrain pairing via latent intents, yet relies on noisy trial and error in
simulation, making precise tracking and stable foot placement difficult (Appendix~\ref{app:abl20k} compares world-model
and model-free training under the same height-map input). Differentiable world models such as
SuperMimic~\cite{supermimic} achieve accurate tracking via analytic gradients on flat ground, while terrain-aware world
models such as DynaMimic~\cite{dynamimic} still require terrain-paired references. Consequently, no existing method
learns terrain-adaptive whole-body tracking from unpaired flat-ground references through a differentiable world model.

This raises a central question: \emph{why does first-order whole-body tracking from unpaired flat-ground references
degrade on complex terrain?} While flat-ground references convey high-level task intent and coordination, complex terrain
alters feasible footholds and contact switches (and may require posture or timing adaptation), exposing \textbf{three
gradient bottlenecks}. First, \textbf{foothold guidance lacks a planar gradient}: piecewise-constant height maps on
stairs and platforms yield zero derivative with respect to planar foot position almost everywhere, leaving the
optimizer with no direction to shift feet off edges. Second, \textbf{contact switches yield biased load gradients}:
load-bearing support is a force event, so approximating it from foot clearance in imagination distorts gait rewards and
their gradients. Third, \textbf{contact gradients need an unbroken kinematic path to the actions}: unless the world model
recomputes terrain-relative geometry through forward kinematics at its input, action gradients cannot pass through the link
clearances that drive the model's subsequent contact and dynamics predictions. We hypothesize that the difficulty of first-order whole-body tracking on complex terrain arises
in part from these missing or inaccurate terrain- and contact-related gradients, and that explicitly grounding them in
local terrain geometry and predicted contact events improves motion fidelity and contact quality without terrain-paired
references.

Guided by this hypothesis, we propose \textbf{SHADOW}, a perceptive whole-body generalist controller trained through a
terrain-grounded differentiable world model that constructs these gradient pathways directly. For foothold guidance, we
preserve the flat-ground reference, measure terrain-affected errors relative to local ground with lower-body
tolerances that adapt to terrain relief $\rho$ (staying strict on flat ground), and attach a value-preserving planar foothold gradient
that steers feet away from stair edges without altering the forward cost. For contact dynamics and load gradients, the
world model recomputes terrain-relative geometry from predicted poses through forward kinematics at every imagined
step. This recomputation does more than supply terrain features: it establishes the link gradient, an analytic kinematic path
from actions to contact-related rewards. The world model also predicts calibrated contact probabilities, which yield
unbiased expected rewards and differentiable load gradients for affine gait terms. Continuing episodes through falls with a dense stand-up recovery cost and
path re-anchoring teaches stand-up recovery within the same loop, and the same world model fine-tunes a distilled
depth-image student for onboard deployment.

We evaluate our controller and test the gradient hypothesis on seven terrain families with LaFAN and 9{,}016 unseen
BONES-SEED motions (over 89{,}000 paired trials), alongside gradient-alignment tests and backward-only ablations.
Compared with the perceptive model-free baseline P-BFM~\cite{pbfm}, our controller lowers root-relative MPJPE
by 29\,\% on LaFAN, raises whole-sole support on descending stairs from 55.2\,\% to 78.3\,\% across both datasets, and
raises LaFAN push recovery from 40.2\,\% to 66.4\,\%, widening to 31.8 percentage points under actuator randomization.
Whereas the blind world-model baseline SuperMimic~\cite{supermimic} frequently fails on stairs, our controller achieves
98.1\,\% success on unseen motions across all seven terrain families. In backward-only ablations,
detaching the link gradient (the path from contact through forward kinematics to the actions) leaves forward contact predictions identical yet cuts
multi-step gait gradient alignment to about a quarter and causes the largest drop in stair success, tracking accuracy, and
push recovery. On a physical Unitree G1 (Figs.~\ref{fig:teaser} and~\ref{fig:real}), the same onboard depth-image student
tracks motions ranging from walking and running to forward rolls, cartwheels, and side flips across indoor and outdoor terrains.

Our main contributions are as follows.
\begin{itemize}
  \item \textbf{Terrain-relative objective and planar foothold gradient.} Our tracking objective accounts for the local
  ground. A planar foothold gradient guides the feet away from stair edges while preserving the original foothold cost in
  the forward pass.

  \item \textbf{Terrain-grounded world model and link gradient.} Our world model preserves the link gradient from
  contact-related rewards back to earlier actions. A contact head predicts the probability that each foot bears load and
  gives gait rewards a smooth signal.

  \item \textbf{Experimental validation and onboard deployment.} We test the gradient hypothesis with gradient-alignment
  measurements and backward-only ablations on paired benchmarks, and transfer the privileged height-map teacher to an onboard
  depth-image student, fine-tuned through the same world model and deployed on a Unitree G1.
\end{itemize}


\section{Related Work}
\label{sec:related}

\subsection{Whole-Body Motion Tracking}
\label{sec:rw-trackers}

Physics-based motion tracking trains a controller to reproduce reference
motions while satisfying the robot's contact dynamics. Early methods
demonstrated expressive simulated skills from individual motion
clips~\cite{deepmimic}; subsequent systems scaled tracking to large
motion libraries and improved robustness by exposing the policy to
failure states~\cite{phc}. Recent work has transferred increasingly
diverse and dynamic motions to humanoid robots, including live
whole-body teleoperation~\cite{omnih2o}, agile motion
imitation~\cite{asap,beyondmimic}, and generalist tracking through larger
motion datasets and policy models~\cite{sonic}.

These trackers differ in how simulator experience is converted into
policy updates. On-policy methods commonly optimize sampled returns
with PPO~\cite{ppo}, whereas off-policy methods reuse transitions
through experience replay~\cite{flashsac}. Such methods estimate policy
updates from sampled experience without directly differentiating through
the dynamics. Model-based approaches can reuse collected transitions
to learn dynamics models; for example, RWM~\cite{rwm} applies PPO to
trajectories generated by a learned world model.

Another line of work obtains policy gradients by differentiating through
dynamics. SHAC~\cite{shac} backpropagates through short trajectories of a
differentiable simulator and bootstraps the remaining return with a
critic. Model-based SVG~\cite{svg} and SuperTrack~\cite{supertrack}
instead differentiate through learned dynamics. SuperMimic
~\cite{supermimic} applies this approach to humanoid motion tracking, but
its formulation is developed and evaluated on flat ground. On uneven
terrain, the dynamics and tracking objective must also account for
contacts that vary with the local ground geometry. 

\subsection{Perceptive Locomotion and Terrain-Aware Tracking}
\label{sec:rw-terrain}

Perceptive locomotion policies use elevation maps, depth images, or point clouds to adapt goal- or
velocity-conditioned behaviors to the surrounding geometry. They have demonstrated traversal over sparse footholds
and challenging natural or constructed terrain~\cite{agarwal,robotparkour,extremeparkour,humanoidparkour,beamdojo,hikingwild,rawpixels},
as well as collision avoidance in cluttered and dynamic environments~\cite{omniperception,safehumanoidlocomotion}.
AME~\cite{attentionmap}, for example, uses an attention-based elevation-map encoder to emphasize regions relevant to
future footholds. These systems establish effective terrain perception and locomotion adaptation, but their primary
objective is traversal rather than preserving the frame-indexed upper-body motion and temporal structure of a
prescribed whole-body reference. Attention-based Contacts~\cite{attentioncontacts} moves toward goal-directed
whole-body mobility, using terrain-paired motion data as a training prior.

Terrain-aware whole-body trackers can be distinguished by how the reference motion is related to the terrain. One
line of work supplies references that are already consistent with the terrain: PHP~\cite{php} composes motions from a
skill database through motion matching, Deep Whole-body Parkour~\cite{deepwholebody} and DynaMimic~\cite{dynamimic}
train with terrain-paired references, and Perceptive BFM~\cite{perceptivebfm} synthesizes terrain-adapted references
offline. Such references provide feasible body--terrain contacts, but require the relevant motion--terrain
combinations to be paired or constructed before policy learning.

A second line directly combines flat-ground motions with independently
selected terrain. P-BFM~\cite{pbfm} encodes motion commands as latent
intents, conditions the policy on depth observations, and supports
terrain-aware recovery. PGMT~\cite{pgmt} retains flat-ground references
and relaxes lower-body tracking constraints according to the terrain
type and curriculum level of the training tile. However, such
terrain-dependent relaxation is based on training metadata and does not
directly account for local variations in terrain geometry. We instead
adapt the tracking objective to locally perceived terrain and optimize
the policy through a terrain-grounded world model.

\providecommand{\sg}{\operatorname{sg}}
\providecommand{\R}{\mathbb{R}}
\ifdefined\proposition\else\newtheorem{proposition}{Proposition}\fi
\ifdefined\proofsketch\else
\newenvironment{proofsketch}{\par\noindent\textit{Proof.}\ }{\par\medskip}
\fi

\section{Method}
\label{sec:method}

We train a perceptive whole-body generalist controller through a terrain-grounded world model, enabling a single policy
to track unpaired flat-ground references across complex terrain and deploy on a physical humanoid robot using onboard
depth sensing (Fig.~\ref{fig:overview}). Following Fig.~\ref{fig:overview} from panel~(a) to~(c),
we present the training loop (Sec.~\ref{sec:setting}), the terrain-grounded world model (Sec.~\ref{sec:wm}),
the terrain-relative objective with fall recovery and policy updates (Sec.~\ref{sec:objective}), and onboard depth transfer
(Sec.~\ref{sec:policy}).

\makeatletter
\DeclareRobustCommand{\seefig}[1]{\ifcsname r@#1\endcsname, Fig.~\ref{#1}\fi}
\makeatother
\begin{figure*}[t]
  \centering
  \includegraphics[width=\textwidth]{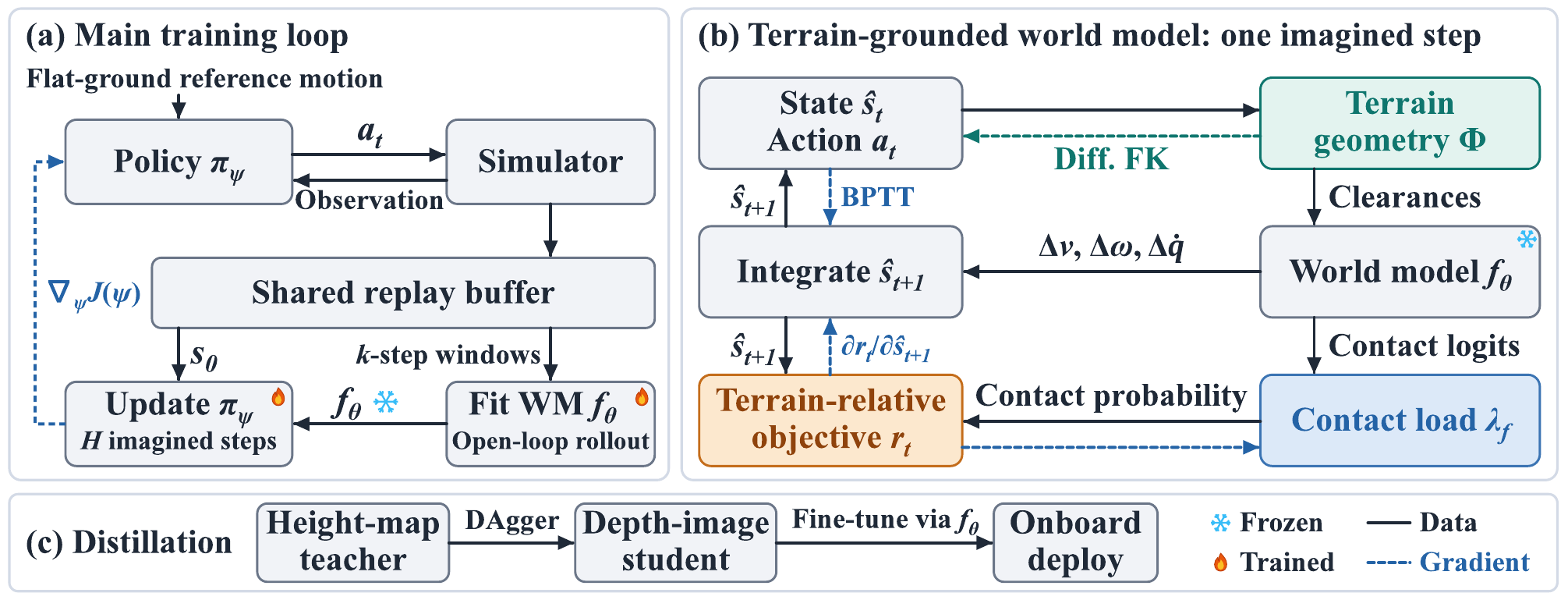}
  \caption{\textbf{Training and deployment.} (a)~Main training loop. The policy $\pi_\psi$ tracks flat-ground reference
  motions in simulation and stores its rollouts and per-body contact labels in a shared replay buffer.
  Each iteration fits the world model (WM) $f_\theta$ on $k$-step windows from the buffer, then freezes it and updates the
  policy with the gradient $\nabla_\psi J(\psi)$ of an $H$-step imagined return that starts from replayed states $s_0$.
  (b)~One imagined step. From the predicted state $\hat s_t$ and the action $a_t$, the terrain geometry $\Phi$ (teal\seefig{fig:linkpath}) recomputes link and sole clearances and a local height grid. The world model predicts velocity
  increments, integrated into the next state $\hat s_{t+1}$, and contact logits for nine contact bodies. The
  contact load $\lambda_f=\sigma(\ell^f)$ (blue\seefig{fig:contactload}) is the contact probability of foot $f$, and the
  terrain-relative objective $r_t$ (orange\seefig{fig:objective}) scores $\hat s_{t+1}$ together with $\lambda_f$.
  Dashed arrows trace the reward gradient back to the actions through differentiable forward kinematics (Diff.\ FK) and
  backpropagation through time (BPTT); it also passes through $f_\theta$, whose weights stay frozen. (c)~Distillation.
  DAgger transfers the height-map teacher to a depth-image student, which is then fine-tuned through the world model. Only
  the student runs onboard.}
  \label{fig:overview}
\end{figure*}

\subsection{Problem Formulation and Overview}
\label{sec:setting}
\label{sec:loop}

Let the robot state be $s_t = (p_t, R_t, v_t, \omega_t, q_t, \dot q_t)$, comprising root position and orientation, root
linear and angular velocities, and joint positions and velocities. At deployment, the policy outputs joint position
targets $a_t$ at each step using only onboard inputs: a short proprioceptive and action history, a short window of
future flat-ground reference poses together with derived heading and velocity commands, and onboard depth observations.
Reference motions and execution terrains are sampled independently, the reference never contains terrain information,
and neither height maps nor the world model are used at deployment.

This task is challenging because terrain adaptation and motion tracking pull in opposite directions. Tracking
flat-ground trajectories frame by frame causes tripping on steps, whereas broadly relaxing tracking constraints
degrades posture and causes the global trajectory to drift. A generalist controller must therefore preserve fidelity at
two levels: local whole-body motion fidelity in the body frame, retaining reference coordination and style as closely
as the terrain permits, and global root tracking in the world frame, closely following the reference pelvis heading and
planar velocity.

\noindent\textbf{Main training loop.}
As illustrated in Fig.~\ref{fig:overview}a, training alternates between simulation data collection,
world-model fitting, and first-order policy updates. The current policy $\pi_\psi$ collects simulator transitions on
independently sampled flat-ground motions and terrains. We fit the world model $f_\theta$ to short windows from replay,
then freeze $f_\theta$ and update $\pi_\psi$ by differentiating the imagined return through multi-step rollouts;
gradients propagate back to predicted states and actions across the horizon. Each iteration collects fresh simulator
data and refits $f_\theta$, following a brief model and critic warm-up before the first policy update. Making this
first-order loop work on complex terrain requires both a world model that preserves contact-related gradient pathways
through local terrain geometry (Sec.~\ref{sec:wm}) and an objective that supplies clear foothold and recovery gradients
without modifying flat-ground references (Sec.~\ref{sec:objective}).

\subsection{Terrain-Grounded World Model}
\label{sec:wm}

On complex terrain the world model has two jobs: its rollouts must capture sharp swing--stance transitions and
edge-sensitive contacts without compounding error, and its backward pass must carry unbroken gradients from
contact-related rewards to the actions. Two coupled modules, teal and blue in Fig.~\ref{fig:overview}b, serve these
roles.

\begin{figure}[t]
  \centering
  \setlength{\abovecaptionskip}{3pt}
  \includegraphics[width=\columnwidth]{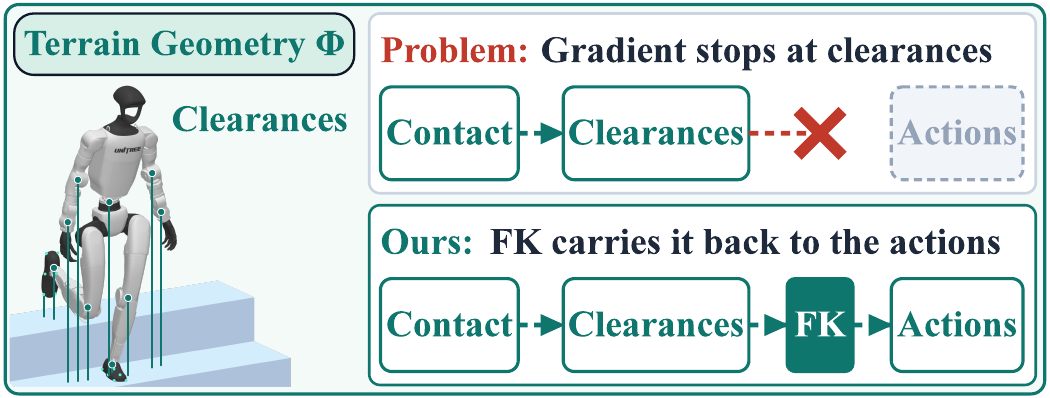}
  \caption{\textbf{Terrain geometry $\Phi$.} Left: vertical clearances of the nine contact bodies and the sole grids (subset
  drawn) over the terrain below them. Right: the backward pass. With clearances as constant inputs, the contact gradient
  through them (dashed) stops there; $\Phi$ carries it through forward kinematics (FK) and the predicted pose to earlier
  actions. The forward predictions are the same in both cases.}
  \label{fig:linkpath}
\end{figure}

\noindent\textbf{Terrain geometry $\Phi$.}
Contact depends on each link's clearance, its height above the terrain directly below, but the robot state $s_t$ alone
does not express this relation. Supplying it as a constant input lets the model predict contact, yet the contact
gradient then misses how earlier actions moved the links. $\Phi$ therefore computes this geometry through
differentiable forward kinematics, giving the reward gradient a kinematic path from contact back to the actions, the
\emph{link gradient} (Fig.~\ref{fig:linkpath}).

Rather than predicting high-dimensional sensory observations, the world model $f_\theta$ is a deterministic MLP that
predicts body-frame increments of root linear velocity, root angular velocity, and joint velocities, together with
contact logits for nine contact bodies (feet, knees, pelvis, elbows, and wrists):
\begin{equation}
  (\Delta v_t, \Delta\omega_t, \Delta\dot q_t, \ell_t) = f_\theta\big(\Phi(s_t, a_t, a_{t-1}, \xi; \mathcal{T})\big),
  \label{eq:wm}
\end{equation}
with the next pose obtained by semi-implicit integration over multiple physics substeps. At every imagined step, $\Phi$
recomputes terrain-relative geometry from the predicted pose and fixed terrain map $\mathcal{T}$: alongside
proprioception, delayed commands, saturated PD torques, and physical parameters $\xi$, it recomputes vertical
clearances and velocities under the sole grid and contact bodies, plus a local height grid around the pelvis.
Forward kinematics stays in the computation graph,
so gradients from predicted dynamics and contact logits flow back through link clearances and poses to earlier
actions; terrain height lookups are treated as constants, and the planar foothold gradient is added in the objective
(Sec.~\ref{sec:objective}). Cutting only this link gradient leaves the forward predictions unchanged, yet cuts the
multi-step gait gradient alignment to about a quarter and degrades control (Secs.~\ref{sec:contacthead} and~\ref{sec:ablations}).

To reduce errors that build up over several steps and train the contact head, we use $f_\theta$ to predict $k$ steps in
a row from the first simulator state in each replay window. We use the recorded commands and feed each predicted state
back into the model for the next step. We minimize
\begin{equation}
  \begin{aligned}
  \mathcal{L}(\theta) &= \frac{1}{k}\sum_{j=1}^{k}\!\big(e_j^{\text{state}} + w_{\text{vel}}\,e_j^{\text{vel}} + w_{\text{con}}\,e_j^{\text{con}}\big), \\
  e_j^{\text{con}} &= \sum_{b} w_b\,\mathrm{BCE}(\ell_{j-1}^{b}, c_{j-1}^{b}),
  \end{aligned}
  \label{eq:wmloss}
\end{equation}
where $e_j^{\text{state}}$ and $e_j^{\text{vel}}$ denote the normalized state error and root velocity error between
predicted state $\hat s_j$ and true state $s_j$, and $c_{j-1}^b$ indicates whether the vertical terrain force on body
$b$ exceeds 1\,N during the transition to $s_j$.

\noindent\textbf{Contact load $\lambda_f$.}
Whether a foot bears weight is a contact-force event that cannot be inferred reliably from foot clearance alone. In
imagination, we therefore replace the binary simulator contact label $c_f$ with the model's predicted contact probability
$\lambda_f = \sigma(\ell^f)$ for each foot, the probability that the vertical terrain force on it exceeds 1\,N
($c_f=1$). When this probability is calibrated, any gait reward that is affine in $c_f$
keeps its expected value and becomes differentiable in the actions (Fig.~\ref{fig:contactload}):

\begin{figure}[t]
  \centering
  \includegraphics[width=\columnwidth]{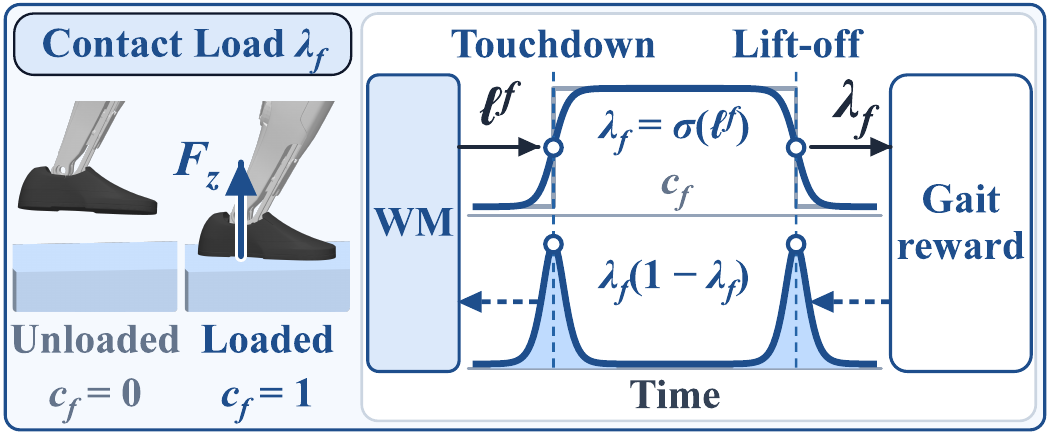}
  \caption{\textbf{Contact load $\lambda_f$.} Left: one foot before and after touchdown; $c_f$ marks whether it bears weight
  (vertical terrain force $F_z>1$\,N). Right: in imagination, the world model (WM) predicts the contact logit $\ell^f$, and
  the gait reward reads the predicted probability $\lambda_f=\sigma(\ell^f)$ in place of the binary label $c_f$, which has no gradient. The reward
  gradient (dashed arrows) returns through the model to the actions, weighted by $\lambda_f(1-\lambda_f)$, which is largest
  at $\lambda_f=0.5$, around touchdown and lift-off (circles). Curves are illustrative.}
  \label{fig:contactload}
\end{figure}

\begin{proposition}[Expected reward under load substitution]
\label{prop:load}
Fix the reference masks in a gait reward $r=\alpha+\sum_f\beta_f c_f$, so $\alpha$ and $\beta_f$ are constants.
Let $z=\Phi(\hat s_t,a_t,a_{t-1},\xi;\mathcal T)$ and suppose
$\sigma(\ell^f(z))=P(c_f=1\mid z)$ for each foot. The first identity below follows at $z$.
If the equality holds along a differentiable input path in a neighborhood of $a_t$, the second identity follows
along that path:
\begin{equation}
  \begin{aligned}
  \mathbb{E}[r \mid z] &= \alpha + \textstyle\sum_f \beta_f\, \sigma(\ell^f), \\
  \nabla_{a_t} \mathbb{E}[r \mid z] &= \textstyle\sum_f \beta_f\, \sigma(\ell^f)\big(1-\sigma(\ell^f)\big)\, \nabla_{a_t} \ell^f .
  \end{aligned}
  \label{eq:load}
\end{equation}
\end{proposition}
\begin{proofsketch}
Since $\mathbb{E}[c_f \mid z] = P(c_f=1\mid z) = \sigma(\ell^f)$, linearity of expectation gives the first identity.
Differentiating it with $\sigma' = \sigma(1-\sigma)$ gives the second.
\end{proofsketch}

Because binary cross-entropy is a strictly proper scoring rule~\cite{gneiting}, supervising the contact head
with~\eqref{eq:wmloss} drives $\sigma(\ell^f)$ toward the true conditional contact probability. Moreover, the sigmoid
sensitivity $\lambda_f(1-\lambda_f)$ concentrates policy gradients around physical touchdown and lift-off transitions
($\lambda_f \approx 0.5$), while $\nabla_{a_t}\ell^f$ routes them back through both the dynamics MLP and the
differentiable terrain geometry $\Phi$ (verified against simulator rollouts in Sec.~\ref{sec:contacthead}).

\subsection{Terrain-Relative Objective}
\label{sec:objective}
\label{sec:falls}

\begin{figure}[t]
  \centering
  \includegraphics[width=\columnwidth]{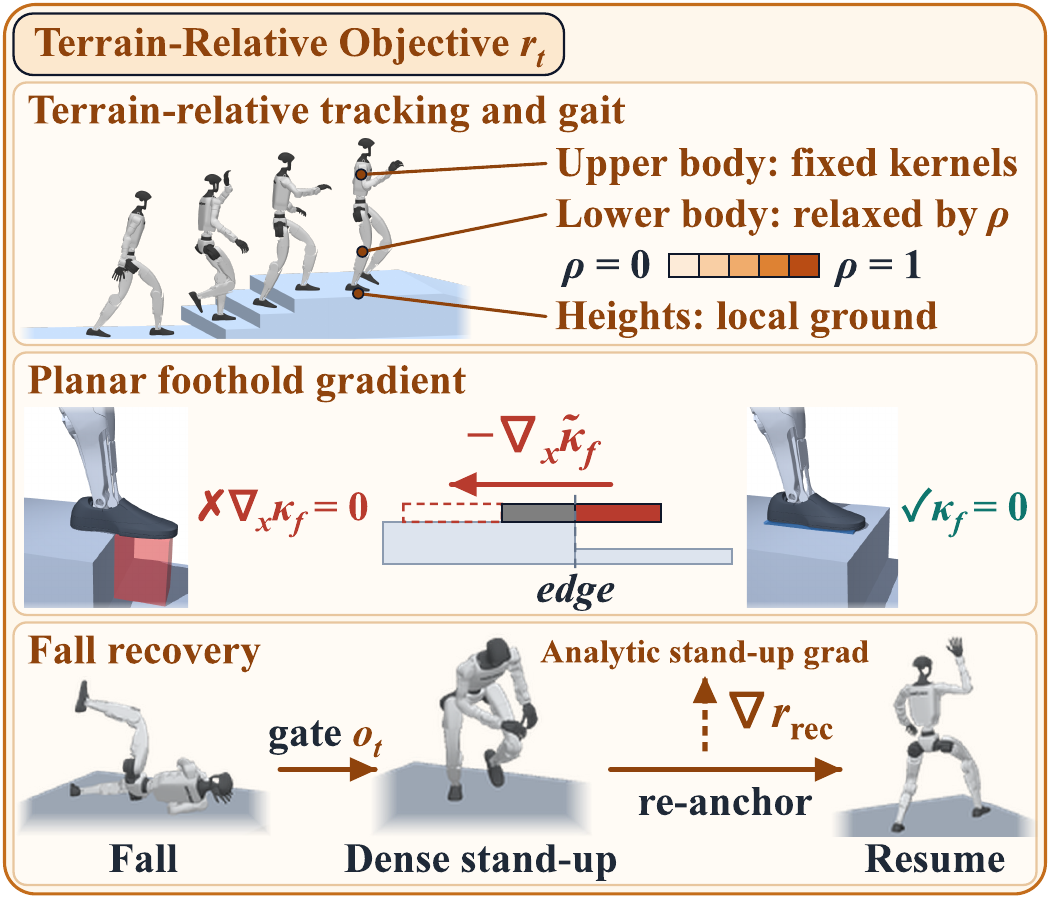}
  \caption{\textbf{Terrain-relative objective $r_t$.} Top: the upper body tracks the flat-ground reference with fixed
  kernels, lower-body tolerances widen with terrain relief $\rho$ (0 on the flat ground, 1 on the stairs), and heights are measured above the local ground.
  Middle: the fraction $\kappa_f$ of the sole cut off by a terrain edge (red) has zero gradient in the planar foot position $x_f$;
  the surrogate $\tilde\kappa_f$ keeps its value and adds a finite-difference gradient that steers the foot back onto the
  tread. Bottom: ordinary falls do not end the episode. The off-reference gate $o_t$ blends tracking into a dense stand-up recovery cost $r_{\text{rec}}$,
  whose analytic gradient guides the robot up, and the reference path is re-anchored at its current pose so that tracking resumes.}
  \label{fig:objective}
\end{figure}

Rather than modifying or synthesizing terrain-adapted references, we preserve the flat-ground reference and rewrite how
tracking errors, footholds, and fall recovery are scored on the predicted transition $(\hat{s}_{t+1}, \lambda_f)$
(Fig.~\ref{fig:objective}).

\noindent\textbf{Terrain-relative tracking and gait.}
Across varying ground relief, a flat-ground reference largely preserves the intended upper-body posture and heading,
whereas lower-body trajectories and absolute heights must adapt to local support geometry. We therefore track arm
joints, hand positions in the torso frame, torso tilt and angular velocity, and global heading with fixed kernels on
every terrain. From the height range of the local map ahead of the pelvis, we compute local terrain relief
$\rho \in [0, 1]$ and smoothly widen tracking tolerances for the legs, waist, foot placement relative to the pelvis,
and upright tilt with $\rho$, while allowing moderate forward slowdown without running ahead or drifting sideways. Foot
height is measured above the highest ground under the sole and along its near-term path, and pelvis height above the
load-weighted supporting ground; because $\rho$ is read directly from local terrain, tracking stays strict on flat
ground ($\rho = 0$) and relaxes only where relief requires adaptation.

To preserve gait rhythm, let $P_f$ mark the reference stance phase (excluding pre-lift-off transition frames), $S_f$
mark frames away from reference contact switches, $C_f \in \{0, 1\}$ denote the reference contact label, and
$\lambda_f$ denote the contact load (the binary label $c_f$ in simulation and the predicted probability $\sigma(\ell^f)$
in imagination). We define two affine gait rewards:
\begin{equation}
  \begin{aligned}
  r_{\text{plant}} &= -\textstyle\sum_f P_f\,(1-\lambda_f), \\
  r_{\text{time}} &= \tfrac{1}{2}\textstyle\sum_f S_f\,\lambda_f\,(2C_f - 1).
  \end{aligned}
  \label{eq:gait}
\end{equation}
The first penalizes an unloaded stance foot, while the second rewards contact timing aligned with the reference. By
Proposition~\ref{prop:load}, calibrated contact probabilities keep their expected values in imagination and make them
differentiable. A non-affine regularizer $r_{\text{tap}}$ further suppresses unintended foot taps, and all gait terms
disable during floor or inverted acrobatic poses (Appendix~\ref{app:impl}).

\noindent\textbf{Planar foothold gradient.}
Relaxing lower-body tolerances alone still leaves feet landing on stair edges. Whenever a foot bears weight or descends
close to the ground (indicated by $\eta_f$), we penalize the fraction $\kappa_f$ of the discrete sole grid cut off by
terrain steps:
\begin{equation}
  r_{\text{hold}} = -\sum_f \sg\!\big[\max(\lambda_f, \eta_f)\big] \min(\kappa_f / \kappa_{\max},\, 1),
  \label{eq:foothold}
\end{equation}
where $\kappa_{\max} = 0.4$ is the saturation threshold, and the stop-gradient gate $\sg[\cdot]$ blocks the direct
gradient of this cost with respect to the load gate.

However, height-map lookups on stairs and platforms are piecewise constant and yield zero gradient with
respect to the planar foot position $x_f$~\cite{suh}, leaving a first-order optimizer with no direction to move the foot.
Following a straight-through estimator~\cite{bengio}, we attach a planar surrogate gradient without changing the
forward cost value:
\begin{equation}
  \begin{aligned}
  \tilde\kappa_f &= \kappa_f(x_f) + \hat\nabla\kappa_f^\top (x_f - \sg[x_f]), \\
  \hat\nabla\kappa_f &= \sum_{a} \frac{\kappa_f(x_f + \delta_a) - \kappa_f(x_f - \delta_a)}{2\|\delta_a\|^2}\,\delta_a,
  \end{aligned}
  \label{eq:planar}
\end{equation}
where $\delta_a$ is one grid spacing along or across the sole, and $\kappa_f$ is replaced by $\tilde\kappa_f$
in~\eqref{eq:foothold}.

\begin{proposition}[Planar foothold gradient]
\label{prop:planar}
Let the ground height $g : \R^2 \to \R$ be piecewise constant on cells whose boundary set $\mathcal{B}$ has Lebesgue
measure zero (stairs, platforms, boxes), and let $\kappa(x)$ depend on the foot's planar position $x$ only through
lookups $g(x + u_1), \dots, g(x + u_P)$ at fixed sole offsets $u_p$. Then
\begin{enumerate}
  \item[(i)] $\nabla_x \kappa(x) = 0$ for almost every $x$.
  \item[(ii)] For orthogonal spacings $\delta_a$ of length $d_a$, write $\hat\delta_a=\delta_a/d_a$.
  The backward pass of~\eqref{eq:planar} assigns the component
  $[\kappa(x+\delta_a)-\kappa(x-\delta_a)]/(2d_a)$ along $\hat\delta_a$, preserving the forward value.
  Wherever $\kappa$ is continuous at both offsets, this component equals the directional derivative of
  $\bar\kappa_a(x)=(2d_a)^{-1}\int_{-d_a}^{d_a}\kappa(x+t\hat\delta_a)\,dt$.
\end{enumerate}
\end{proposition}
\begin{proofsketch}
(i) The set $\bigcup_p (\mathcal{B} - u_p)$ has measure zero; outside it, all lookups are locally constant around $x$.
(ii) By~\eqref{eq:planar}, the attached directional derivative is $[\kappa(x + \delta_a) - \kappa(x - \delta_a)] / (2 d_a)$,
which equals the derivative of $\bar\kappa_a$ by the fundamental theorem of calculus.
\end{proofsketch}

\begin{figure*}[!t]
  \centering
  \includegraphics[width=\textwidth]{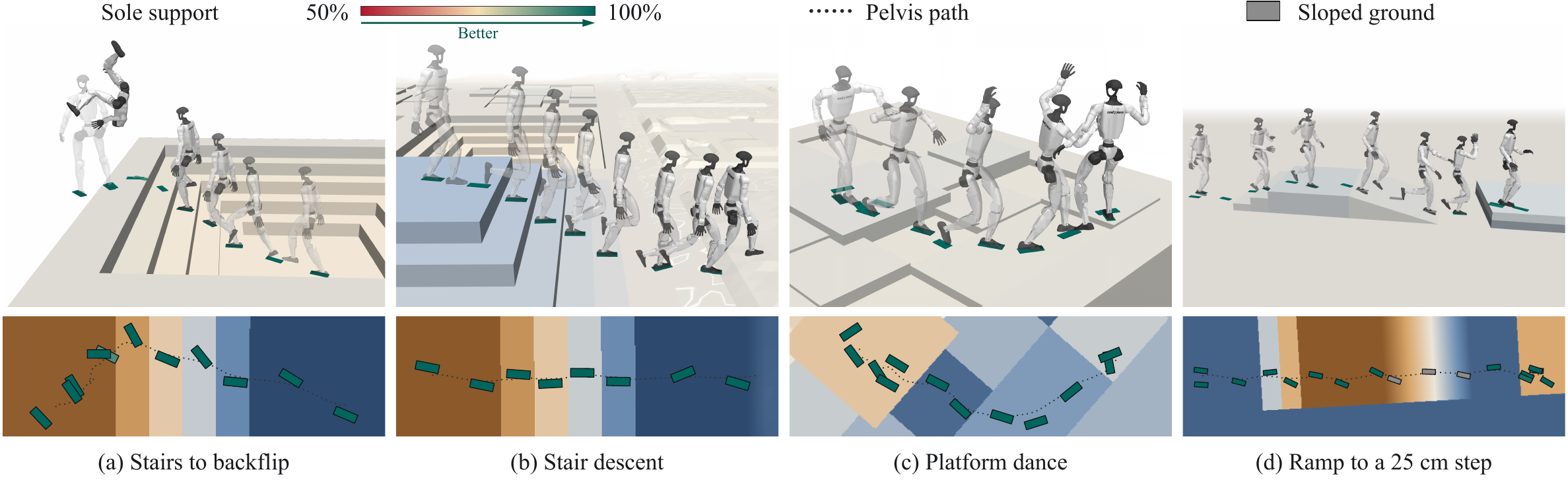}
  \caption{Footholds in four simulated motions. Footprint color shows the average fraction of the sole
  supported by one tread during a loaded stance, with teal indicating greater support. The terrain shading
  uses blue for lower elevation and brown for higher elevation.}
  \label{fig:foothold_examples}
\end{figure*}

A component is nonzero exactly when its two offset costs differ, so under an active gate and an unsaturated penalty the
reward steers the foot toward lower cut-off (Fig.~\ref{fig:foothold_examples}). Because the planar foothold gradient enters
directly here, the world model can treat terrain height lookups as constants. Complementary terrain costs enforce
clearance over rising edges, penalize unintended limb or trunk contact, and encourage flat-sole support on level
stances (Appendix~\ref{app:impl}).

\noindent\textbf{Fall recovery.}
The same loop also learns to stand up. Ordinary falls do not end an episode. Instead, pelvis-height and torso/pelvis tilt errors define a smooth
off-reference gate $o_t \in (0, 1)$ that blends tracking rewards into a dense stand-up recovery cost (keeping
smoothness and joint-limit terms active) and re-anchors the reference path at the robot's current pose so the policy
resumes tracking in place after standing up. Floor and inverted acrobatic poses are exempted, and hard termination
$d_t$ triggers only upon severe drift or prolonged failure to stand (Appendix~\ref{app:impl}). Including off-reference
starts in simulation and imagination and oversampling post-fall windows during world-model fitting allow both model and
policy to cover stand-up dynamics within the same loop.

\noindent\textbf{Policy updates.}
Each policy update starts from a replay state $s_0$ and rolls the policy out for $H$ steps through the frozen
$f_\theta$. At every step, imagined observations computed from $\hat{s}_t$ and $\mathcal{T}$ are fed back to $\pi_\psi$,
and the predicted transition $(\hat{s}_{t+1}, \lambda_f)$ is scored by the objective above, so the link gradient
through $\Phi$, the calibrated contact probabilities~\eqref{eq:load}, and the planar foothold gradient~\eqref{eq:planar} all reach the
actions. The policy maximizes
\begin{equation}
  J(\psi) = \mathbb{E}\!\Big[\sum_{t=0}^{H-1} \gamma^t c_t \big(r_t - w_d d_{t+1}\big) + \gamma^H c_H V_\phi(x_H)\Big],
  \label{eq:objective}
\end{equation}
where $V_\phi$ is a multi-head critic fit to imagined $\lambda$-returns, $x_H$ is its privileged observation at the
final imagined state $\hat{s}_H$, and $c_{t+1} = c_t(1 - d_{t+1})$ ($c_0 = 1$) is the survival weight.

\subsection{Onboard Deployment with a Depth Camera}
\label{sec:policy}
\label{sec:implementation}

Because the training loop above uses privileged height maps whereas the physical robot relies on onboard depth sensing,
we transfer the learned policy in two stages (Fig.~\ref{fig:overview}c).

\noindent\textbf{Height-map teacher.}
We first train a privileged height-map teacher following Secs.~\ref{sec:setting}--\ref{sec:objective}. The teacher
fuses a future reference embedding (with a detached base-velocity estimate), proprioceptive-action history, and a local
height-map sequence into an MLP with residual connections, with consistent sensor noise applied across real rollouts, replay, and
imagination.

\noindent\textbf{Distillation.}
To deploy onboard, we replace only the teacher's height-map encoder with a convolutional-recurrent encoder over
temporal depth images to form the depth-image student, retaining all remaining modules while keeping the critic privileged.
The student is first distilled online via DAgger~\cite{dagger} to match the teacher's actions, terrain latent, and base
velocity. After a brief warm-up of the critic and world model on student replay, all layers of the student are
fine-tuned end-to-end through the teacher's world-model checkpoint (continuously refit on student replay) under
objective~\eqref{eq:objective} with a fading behavior-cloning term. Imagined depth observations are rendered by
ray-casting predicted poses against known terrain (detached from the gradient graph) under physical, actuator, and
camera randomization. At deployment, only this 50\,Hz depth-image student runs onboard (full dimensions and randomization
ranges in Appendix~\ref{app:impl}).

\FloatBarrier
\section{Experiments}
\label{sec:experiments}

Our policy is the deployed depth-image student (Sec.~\ref{sec:policy}). We first run it on a physical Unitree G1
(Sec.~\ref{sec:real}) and then evaluate it in simulation against two baselines.
We use the released \textbf{P-BFM}~\cite{pbfm} policy, which takes depth images as input.
\textbf{SuperMimic}~\cite{supermimic} trains through a differentiable world model, and its policy uses proprioceptive
history and reference motion. We train its official implementation on our 40 LaFAN clips, first on flat ground until it
tracks every clip and then on the training terrains. We evaluate the checkpoint with the highest terrain success
(Appendix~\ref{app:supermimic}).
All three policies are trained on LaFAN motions~\cite{lafan} (Ours also on one walking and three acrobatic clips),
and all BONES-SEED evaluation clips are held out from training~\cite{bonesseed}.

The experiments address five questions. \textbf{Q1} (Sec.~\ref{sec:tracking}): How does our policy compare with
state-of-the-art baselines in tracking flat-ground references across terrain families, step heights, and motion types? \textbf{Q2} (Sec.~\ref{sec:footholds}): How often does a foot find whole-sole support across a height change? \textbf{Q3}
(Sec.~\ref{sec:pushes}): Does our policy recover from pushes and from lying on the ground? \textbf{Q4}
(Sec.~\ref{sec:robustness}): How sensitive is the deployed policy to actuator randomization? \textbf{Q5} (Secs.~\ref{sec:contacthead} and~\ref{sec:ablations}): What does each component
contribute, and how does blocking a gradient path affect agreement with the simulator?

\subsection{Real-World Deployment}
\label{sec:real}

\begin{figure*}[!t]
  \centering
  \includegraphics[width=\textwidth]{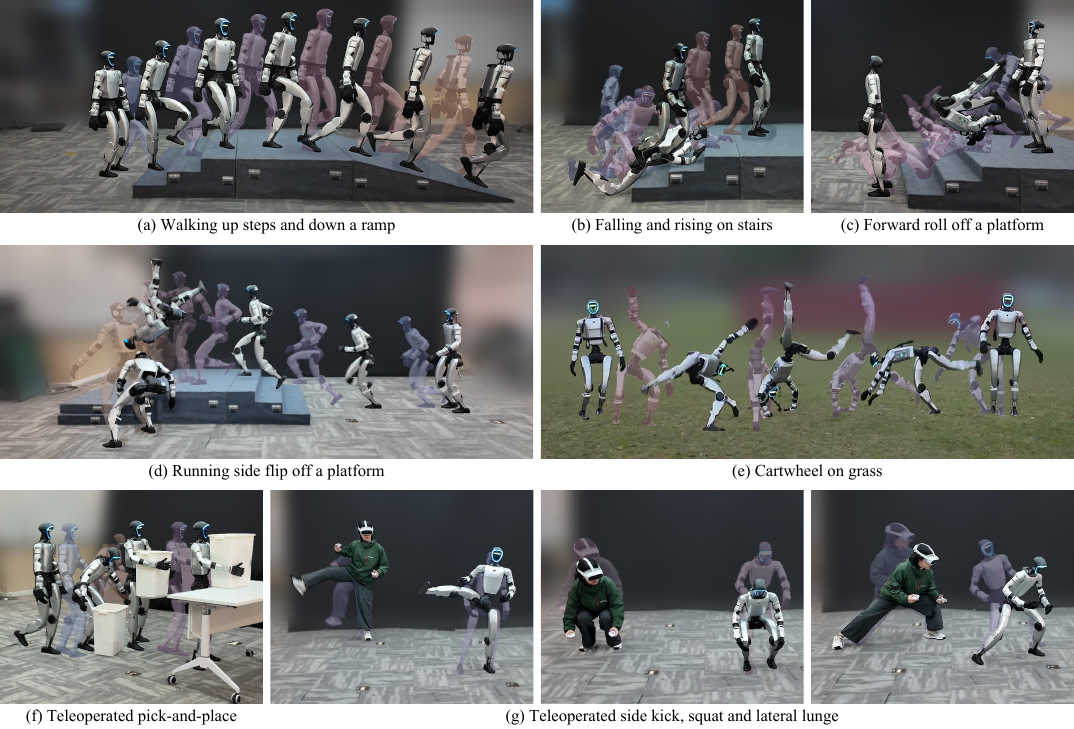}
  \caption{Real-world motion tracking (a)--(e) and teleoperation (f), (g) on the Unitree G1.
  Each sequence comes from a single trial. Opaque poses mark selected instants.
  Translucent poses show intermediate frames, progressing from blue to orange in (a)--(f).
  We space the poses in (e) and (f) horizontally for clarity. In (f), the robot walks to the table on the right,
  lifts the bin, then steps back to the left to set it down. We omit an intervening disturbance. In (g), the operator and robot appear at the same instant, with
  an earlier pose overlaid. Backgrounds are blurred.}
  \label{fig:real}
\end{figure*}

We evaluate transfer from simulation to hardware on a 29-DoF Unitree G1
equipped with an onboard RealSense D435i depth camera. The depth-image student
runs onboard at 50\,Hz and combines depth images with the robot's
proprioceptive feedback to output joint position targets. The same policy
follows prerecorded and live references. Fig.~\ref{fig:teaser} shows
individual frames, and Fig.~\ref{fig:real} overlays successive poses
from each trial. We describe the deployment architecture in
Sec.~\ref{sec:implementation} and the depth preprocessing in Appendix~\ref{app:impl}.

\paragraph{Motion tracking}
The first four rows of Fig.~\ref{fig:teaser} show the policy tracking
flat-ground references on a raised platform. The robot runs up the
steps and across the platform, then descends on the far side. In separate
trials, it performs a running side flip and a cartwheel from the platform
to the floor. The side flip includes an airborne phase, whereas the
cartwheel transfers support through the hands. With a single walking
reference (Fig.~\ref{fig:real}(a)), the robot adjusts swing-foot
clearance and touchdown height as it climbs the steps, crosses the
platform, and descends the ramp.

In Fig.~\ref{fig:real}(b), the reference includes a forward fall and a
rise recorded on flat ground. The robot uses the stair treads for
support as it stands and continues onto the platform.
In Fig.~\ref{fig:real}(c), the robot rolls forward off the platform
and returns to standing. The running side flip in
Fig.~\ref{fig:real}(d) includes an inverted flight phase before the
robot lands on the floor. During the cartwheel on grass in
Fig.~\ref{fig:real}(e), the robot transfers support from its feet to
its hands and back to its feet.

\paragraph{Teleoperation}
The bottom row of Fig.~\ref{fig:teaser} shows the robot following live
whole-body references. In Fig.~\ref{fig:real}(f), the operator guides
the robot to approach a table, lift a bin with both hands, step back,
and lower the bin to the floor before releasing it. Fig.~\ref{fig:real}(g) shows the
operator and the robot performing a side kick, a squat, and a lateral
lunge. The paired poses show how the robot switches to single-leg
support during the kick and widens its stance for the lunge.

\begin{table*}[!t]
  \centering
  \caption{Motion tracking across seven terrain families.}
  \label{tab:tracking}
  \setlength{\tabcolsep}{0pt}
  \begin{tabular*}{\textwidth}{@{\extracolsep{\fill}}lcccccccc@{}}
    \toprule
    & \multicolumn{4}{c}{LaFAN (12{,}628 trials)} & \multicolumn{4}{c}{BONES-SEED test set (77{,}098 trials)} \\
    \cmidrule(lr){2-5}\cmidrule(l){6-9}
    Metric & Ours & P-BFM & SuperMimic & Diff. & Ours & P-BFM & SuperMimic & Diff. \\
    \midrule
    Success (\%) $\uparrow$ & \textbf{95.6} & 87.7 & 62.8 & $+7.9 \pm 0.5$ & \textbf{98.1} & 97.3 & 87.7 & $+0.8 \pm 0.1$ \\
    Falls (\%) $\downarrow$ & \textbf{0.7} & 2.2 & 26.8 & $-1.5 \pm 0.3$ & \textbf{0.2} & \textbf{0.2} & 7.8 & $-0.02 \pm 0.04$ \\
    Joint error (rad) $\downarrow$ & \textbf{0.101} & 0.115 & 0.161 & $-12\,\%$ & \textbf{0.094} & 0.116 & 0.141 & $-19\,\%$ \\
    MPJPE-L (mm) $\downarrow$ & \textbf{44.2} & 62.3 & 103.9 & $-29\,\%$ & \textbf{40.6} & 48.5 & 58.6 & $-16\,\%$ \\
    Hand error (mm) $\downarrow$ & \textbf{43.4} & 65.1 & 97.0 & $-33\,\%$ & \textbf{52.3} & 63.8 & 75.1 & $-18\,\%$ \\
    Foot error (mm) $\downarrow$ & \textbf{76.9} & 117.7 & 190.3 & $-35\,\%$ & \textbf{61.0} & 76.8 & 94.8 & $-21\,\%$ \\
    $E_{\text{vel}}$ (mm/frame) $\downarrow$ & \textbf{6.54} & 9.58 & 13.0 & $-32\,\%$ & \textbf{3.72} & 5.10 & 6.43 & $-27\,\%$ \\
    Torso tilt error ($^\circ$) $\downarrow$ & \textbf{2.63} & 6.54 & 18.4 & $-60\,\%$ & \textbf{4.00} & 5.61 & 10.0 & $-29\,\%$ \\
    Velocity error (m/s) $\downarrow$ & \textbf{0.153} & 0.258 & 0.415 & $-41\,\%$ & \textbf{0.096} & 0.150 & 0.212 & $-36\,\%$ \\
    Final drift (m) $\downarrow$ & \textbf{0.54} & 0.81 & 1.55 & $-34\,\%$ & \textbf{0.36} & 0.55 & 0.80 & $-34\,\%$ \\
    \bottomrule
  \end{tabular*}
  \tablenote{Paired evaluation: every trial is run by all three policies. Left: LaFAN motions used to train all three. Right: the held-out BONES-SEED test set. Every family except flat ground is at difficulty levels 6--10 (stairs: steps of 15--19.5\,cm). For success and falls, Diff.\ gives Ours minus P-BFM in percentage points with the half-width of the paired 95\,\% confidence interval. For errors it gives the relative change from P-BFM. Bold: best value, including ties. Ours is significantly better than both baselines at 95\,\% confidence in every row, except for falls against P-BFM on the BONES-SEED test set.}
\end{table*}

\subsection{Protocol}
\label{sec:protocol}

The nominal tracking and push evaluations run in MuJoCo~\cite{mujoco} at 50\,Hz with fixed actuator parameters. Every trial is executed by all policies with the same
reference window, terrain, start heading and push, so all comparisons are paired. Terrain covers seven families
(flat, rough, slopes, platforms, boxes, stairs up and down). Every family except flat ground is at
difficulty levels 6--10 (one-based indices; stairs with steps of 15--19.5\,cm).
\begin{itemize}
  \item \textbf{LaFAN:} P-BFM's evaluation windows (up to 10\,s), with two start headings per window.
  \item \textbf{BONES-SEED test set:} We randomly sample 10{,}000 regular motion clips from BONES-SEED and keep the
  windows (up to 10\,s) whose reference pelvis height has a median of at least 0.6\,m: 11{,}014 windows from 9{,}016
  clips, one start heading per window.
  \item \textbf{Pushes:} the protocol of P-BFM with a longer push. In every full 10\,s window, a horizontal force of
  50, 100, 150, 200, 250 or 300\,N acts on the pelvis from 2.0 to 2.5\,s. The recovery rates cover every pushed trial.
\end{itemize}
A tracking trial succeeds if the robot completes the scheduled window without falling and meets all three tolerances
in at least 95\,\% of the evaluated frames and in at least 80\,\% of the frames of its final second. The maximum root-relative keypoint error in the heading frame must be at most 0.5\,m,
the error in pelvis height above local ground at most 0.25\,m, and the pelvis tilt error at most $45^\circ$.
Success rate is the percentage of trials that meet this criterion. Appendix~\ref{app:tables} (Table~\ref{tab:sr_rule})
verifies that our advantage persists across looser and stricter frame-tracking thresholds and widens as the criterion
tightens. We also report root-relative MPJPE (MPJPE-L), joint error, keypoint velocity
error $E_{\text{vel}}$, root velocity error, final drift, and the recovery rates of P-BFM: RR@3s (RR@5s) is
the fraction of pushed trials whose heading and root velocity return within $30^\circ$ and 0.5\,m/s of the reference
within 3\,s (5\,s) after the push and stay there until the window ends, even after a fall.

\subsection{Tracking}
\label{sec:tracking}

\begin{figure*}[!t]
  \centering
  \includegraphics[width=\textwidth]{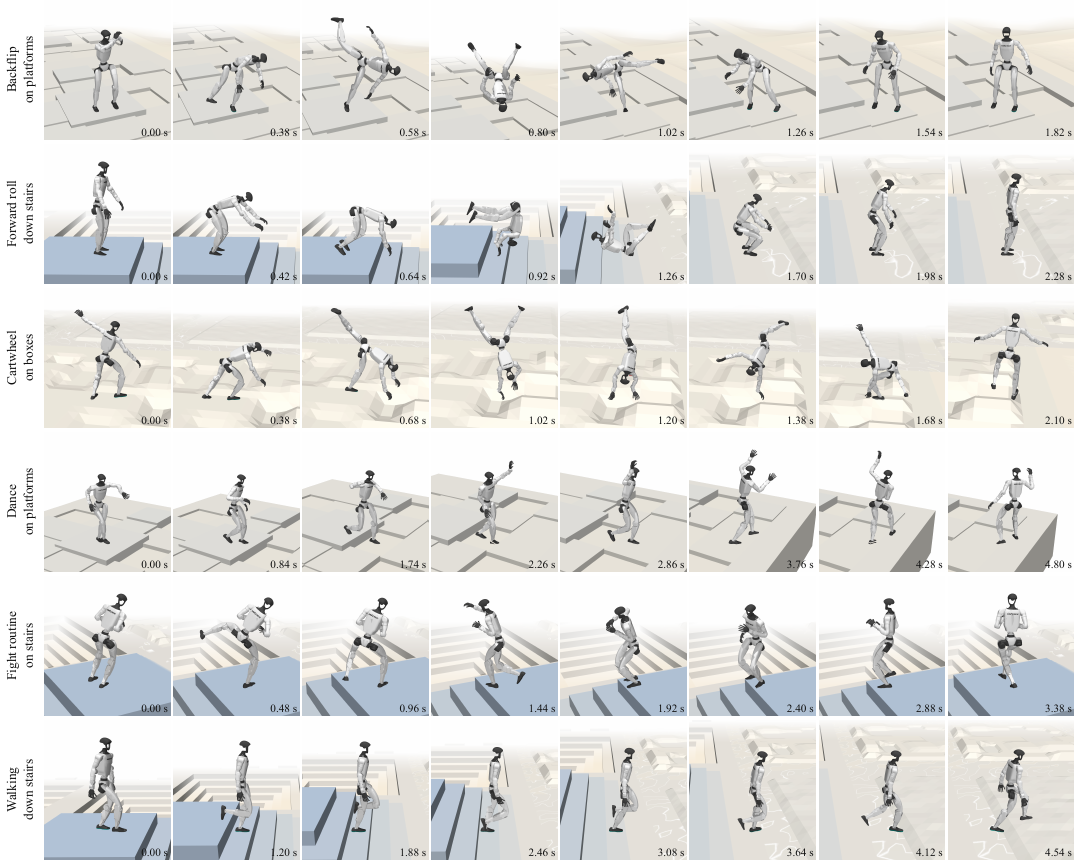}
  \caption{Flat-ground references executed on level-10 terrain in MuJoCo. Each row shows eight frames from one
  continuous rollout. Times are relative to the first frame of each row.}
  \label{fig:sim_skills}
\end{figure*}

Fig.~\ref{fig:sim_skills} shows how flat-ground motions play out on terrain. In the acrobatic examples,
flat-ground backflip, forward-roll, and cartwheel references transfer directly to level-10 platforms, stairs, and
uneven boxes. The lower rows show how foot placement adapts during dance, a fighting routine, and stair descent.

\begin{figure*}[!t]
  \centering
  \includegraphics[width=\textwidth]{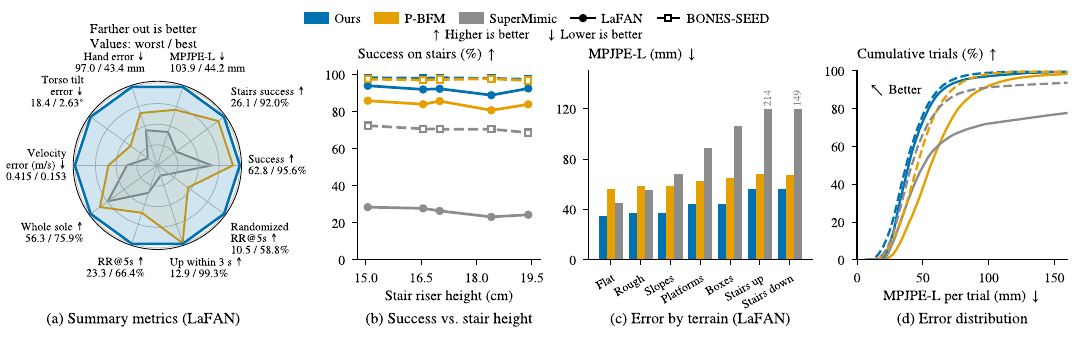}
  \caption{Tracking against the baselines. An upward arrow indicates that higher values are better, and a downward arrow indicates that lower values are better.
  (a) Each label gives the worst and best values observed across the three policies on LaFAN, in the original units.
  Rates are divided by the highest rate and errors are scored as the lowest error divided
  by the policy's error. The normalized scale runs from 0 at the center to 1 (best) at the outer ring. Stair success and whole-sole support use the LaFAN rates in Table~\ref{tab:summary}. RR@5s measures recovery within 5\,s after a push
  and Up within 3\,s measures standing up from lying within 3\,s (Table~\ref{tab:push}). Randomized RR@5s uses actuator randomization
  (Table~\ref{tab:dr}). (b) Stair success at levels 6--10. Each point pools ascent and descent and is plotted at their
  mean riser height. (c) MPJPE-L by terrain on LaFAN. Bars above 120\,mm are cut and labeled with their
  value. (d) Percentage of trials whose MPJPE-L is at or below each error threshold. Curves farther toward the upper
  left indicate lower errors. Solid lines in (b) and (d) denote LaFAN, dashed lines denote the BONES-SEED test set.}
  \label{fig:exp_overview}
\end{figure*}

Table~\ref{tab:tracking} and Fig.~\ref{fig:exp_overview} summarize tracking. On the LaFAN motions all three policies were trained on, our policy succeeds
more often than P-BFM, falls 70\,\% less often, and reduces MPJPE-L by 29\,\%, hand error by 33\,\%
and torso tilt error by 60\,\%. The gain holds on every terrain family: the success rate is higher and MPJPE-L is
11--22\,mm lower on each of the seven families (Fig.~\ref{fig:exp_overview}c, Appendix~\ref{app:tables}). The
whole per-trial distribution of MPJPE-L shifts (Fig.~\ref{fig:exp_overview}d), with a median of 38.9\,mm against 55.9\,mm (P-BFM) and 50.3\,mm (SuperMimic) and a
90th percentile of 65.1 against 94.0 and 294.0\,mm.

On the unseen motions of the BONES-SEED test set, our policy succeeds more often (98.1 vs
97.3\,\%) and is more accurate in every pose error, with 19\,\% lower joint error, and in root motion, with 36\,\%
lower velocity error and 34\,\% less final drift. The success lead also holds across motions: resampling source clips
gives a 95\,\% interval of 0.55--1.02 points (Appendix~\ref{app:testset}).

The blind SuperMimic baseline comes closest to our policy on flat ground (91.4
against 98.2\,\% success on LaFAN, MPJPE-L 45.4 against 34.7\,mm) but fails at height changes: it succeeds in 18.7\,\%
of the LaFAN trials on stairs up and falls in 71\,\% of them, and in 33.4\,\% on stairs down (Appendix~\ref{app:tables}).
Over both stair families the three policies succeed in 92.0, 84.1 and 26.1\,\% of the LaFAN trials (Ours, P-BFM,
SuperMimic) and in 98.0, 97.3 and 70.6\,\% on BONES-SEED.
On the BONES-SEED test set, SuperMimic succeeds in 87.7\,\% of trials overall and 64.8\,\% on stair ascents.

\begin{figure}[!tbp]
  \centering
  \includegraphics[width=\columnwidth]{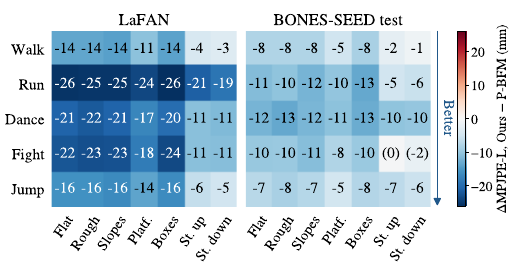}
  \caption{Paired MPJPE-L difference (Ours minus P-BFM, in mm) by reference motion type and terrain family.
  Negative (blue) values indicate lower error for Ours, and positive (red) values indicate lower error for P-BFM. Cell values are rounded to the nearest
  millimeter. Parentheses mark a cell whose paired 95\,\% confidence interval includes zero. Intervals are
  computed separately for each cell. Difficulty levels as in Table~\ref{tab:tracking}.}
  \label{fig:heatmap}
\end{figure}

Fig.~\ref{fig:exp_overview}b resolves the stairs by riser height. Across risers of 15 to 19.5\,cm, the per-height success
on LaFAN stairs lies between 88.9 and 94.0\,\% for our policy, 80.7 and 85.9\,\% for P-BFM, and 23.2 and 28.5\,\% for SuperMimic;
on the BONES-SEED test set Ours stays at or above 97.4\,\% at every height. Fig.~\ref{fig:heatmap} splits the tracking
error by motion type. Mean MPJPE-L is lower for our policy than for P-BFM across all 35 motion--terrain combinations on both LaFAN
and BONES-SEED, with 35/35 LaFAN cells and 33/35 BONES-SEED cells significant at 95\,\% confidence. On LaFAN running references, our policy reduces MPJPE-L relative to P-BFM by 19--26\,mm on every
terrain, and its running success on ascending and descending stairs is 25.0 and 27.9 percentage points (pp) higher.

\begin{table}[!tbp]
  \centering
  \caption{Upper- and lower-body tracking error by terrain.}
  \label{tab:bodypart}
  \setlength{\tabcolsep}{0pt}
  \begin{tabular*}{\columnwidth}{@{\extracolsep{\fill}}llcccccc@{}}
    \toprule
    & & \multicolumn{3}{c}{LaFAN} & \multicolumn{3}{c}{BONES-SEED test} \\
    \cmidrule(lr){3-5}\cmidrule(l){6-8}
    & Terrain & Ours & P-BFM & SM & Ours & P-BFM & SM \\
    \midrule
    Upper & Flat   & \textbf{25.6} & 42.7 & 43.7 & \textbf{33.6} & 42.2 & 46.9 \\
                           & Non-flat & \textbf{28.5} & 45.0 & 99.6 & \textbf{34.4} & 43.8 & 62.4 \\
                           & Stairs & \textbf{34.1} & 50.6 & 160  & \textbf{35.1} & 43.7 & 83.1 \\
    \midrule
    Lower & Flat   & \textbf{33.8} & 58.5 & 49.0 & \textbf{32.9} & 40.0 & 35.4 \\
                           & Non-flat & \textbf{46.8} & 64.5 & 122  & \textbf{39.3} & 44.4 & 57.4 \\
                           & Stairs & \textbf{62.1} & 71.7 & 193  & \textbf{43.1} & 45.4 & 83.7 \\
    \bottomrule
  \end{tabular*}
  \tablenote{Heading-frame MPJPE in mm (root-relative, each pose in its own heading frame) over the tracking trials of Table~\ref{tab:tracking} (on LaFAN, rough, slopes, platforms and boxes use the windows with median reference pelvis height $\ge 0.6$\,m); SM: SuperMimic. Upper body: head, shoulders, elbows and wrists; lower body: hips, knees and ankles. Non-flat: the six families other than flat, including stairs; stairs: up and down. Bold: lowest error; Ours is significantly lower than both other policies in every row (paired, 95\,\%).}
\end{table}

A reference recorded on flat ground still prescribes the upper body on any terrain, but its leg poses partly conflict
with stairs and steps. Table~\ref{tab:bodypart} therefore splits the error by body part. On LaFAN, the upper-body error
of our policy is 33--40\,\% below that of P-BFM on flat ground, on non-flat terrain overall, and on stairs alike, whereas the
lower-body gap shrinks from 42\,\% on flat ground to 13\,\% on stairs, where both policies must lift and place their
legs differently from the reference. On the BONES-SEED test set the upper-body error is 20--21\,\% lower on every
terrain group. For blind SuperMimic, upper-body error on LaFAN increases from 43.7\,mm on flat ground to
160\,mm on stairs.

\subsection{Footholds}
\label{sec:footholds}

Table~\ref{tab:footholds} compares policies across height changes. We count complete, loaded stances
lasting at least two frames on locally level ground when the support height changes by more than 5\,cm
from the same foot's previous eligible stance. At each loaded frame we measure the
fraction of 15 sole samples within 1\,cm of the highest terrain under the foot. A stance has whole-sole support
when its mean fraction is at least 0.9. Among qualifying stances, our policy attains whole-sole support in
78.3\,\% on descending stairs and 74.5\,\% on ascending stairs. P-BFM attains 55.2 and 54.4\,\%,
respectively. On the BONES-SEED test set, whole-sole support during stair descent is 79.3\,\% for our policy and
51.5\,\% for P-BFM. The advantage is largest on stairs, where
treads are narrow. On the wider boxes and platforms, our policy reaches 76.3 and 77.3\,\%, against 74.1 and
77.1\,\% for P-BFM.

\begin{figure}[!tbp]
  \centering
  \includegraphics[width=\columnwidth]{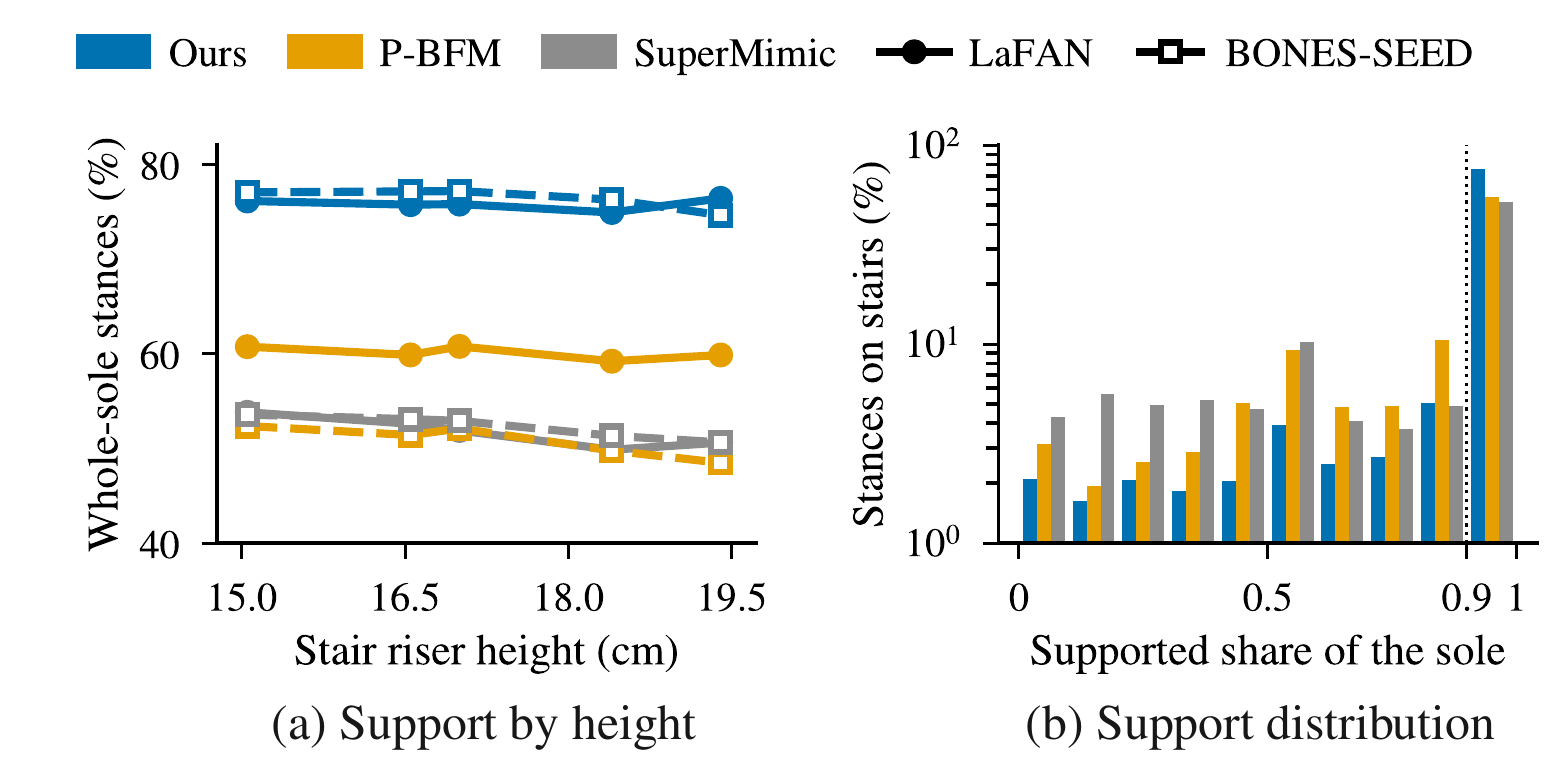}
  \caption{Footholds on stairs. (a) Whole-sole stances (at least 90\,\% of the sole supported) at levels 6--10.
  Each point pools ascent and descent and is plotted at their mean riser height. Solid lines show LaFAN and dashed
  lines show the BONES-SEED test set. (b) Distribution of the supported share of the sole
  (the stance average of the fraction of $5\times3$ sole samples within 1\,cm of the highest terrain under the foot) over
  all stair stances that step onto or off a height change of more than 5\,cm, both test sets, logarithmic scale;
  dotted: the whole-sole threshold.}
  \label{fig:footholds}
\end{figure}

The support advantage persists across riser heights (Fig.~\ref{fig:footholds}a): at every height from 15 to 19.5\,cm,
our policy places the whole sole in 74.9 to 76.4\,\% of its LaFAN stair stances, P-BFM in 59.2 to 60.8\,\% and
SuperMimic in 49.9 to 53.8\,\%; on the BONES-SEED test set Ours stays at 74.6 to 77.2\,\%, both baselines at or below 53.6\,\%.
Fig.~\ref{fig:footholds}b shows the whole distribution: 12.9\,\% of our stair stances leave more than 40\,\% of the
sole unsupported, against 22.7\,\% for P-BFM and 32.9\,\% for SuperMimic.

\begin{table}[!tbp]
  \centering
  \caption{Whole-sole support across height changes.}
  \label{tab:footholds}
  \setlength{\tabcolsep}{0pt}
  \begin{tabular*}{\columnwidth}{@{\extracolsep{\fill}}lcccc@{}}
    \toprule
    & \multicolumn{3}{c}{Whole sole (\%) $\uparrow$} & \\
    \cmidrule(lr){2-4}
    Terrain & Ours & P-BFM & SuperMimic & Diff. (pp) \\
    \midrule
    Stairs down & \textbf{78.3} & 55.2 & 61.1 & $+23.2 \pm 1.0$ \\
    Stairs up   & \textbf{74.5} & 54.4 & 45.1 & $+20.2 \pm 0.9$ \\
    Platforms   & \textbf{77.3} & 77.1 & 67.5 & $+0.3 \pm 0.9$ \\
    Boxes       & \textbf{76.3} & 74.1 & 72.6 & $+2.3 \pm 1.2$ \\
    \midrule
    All         & \textbf{76.4} & 62.3 & 56.3 & $+14.2 \pm 0.5$ \\
    \bottomrule
  \end{tabular*}
  \tablenote{Rates are shares of qualifying stances over 51{,}272 paired LaFAN and BONES-SEED trials.
  Diff.\ is Ours minus P-BFM in percentage points, computed before rounding ($\pm$ half-width of the paired 95\,\% bootstrap interval).
  Bold: highest rate.}
\end{table}

\subsection{Pushes and Falls}
\label{sec:pushes}

\begin{table}[!tbp]
  \centering
  \caption{Recovery from pushes and from lying on the ground.}
  \label{tab:push}
  \setlength{\tabcolsep}{0pt}
  \begin{tabular*}{\columnwidth}{@{\extracolsep{\fill}}lcc@{}}
    \toprule
    & LaFAN & BONES-SEED test \\
    \midrule
    RR@3s (\%) $\uparrow$ & \textbf{57.2} / 30.2 / 15.9 & \textbf{75.5} / 69.2 / 33.3 \\
    RR@5s (\%) $\uparrow$ & \textbf{66.4} / 40.2 / 23.3 & \textbf{82.3} / 78.1 / 41.1 \\
    Pre-push violation (\%) $\downarrow$ & \textbf{17.5} / 39.5 / 40.1 & \textbf{5.1} / 12.2 / 14.8 \\
    \midrule
    Up within 3\,s (\%) $\uparrow$ & \textbf{99.3} / 98.4 / 12.9 & \textbf{99.8} / 98.6 / 4.1 \\
    Up within 5\,s (\%) $\uparrow$ & \textbf{99.7} / 99.1 / 26.8 & \textbf{99.9} / 99.3 / 10.5 \\
    Median time if up (s) $\downarrow$ & \textbf{0.64} / 0.68 / 4.10 & 0.68 / \textbf{0.66} / 4.34 \\
    \bottomrule
  \end{tabular*}
  \tablenote{Entries give Ours / P-BFM / SuperMimic. The upper rows use every pushed trial (5{,}172 LaFAN and
  16{,}212 BONES-SEED pelvis pushes, 50--300\,N for 0.5\,s). The lower rows use 3{,}039 and 7{,}954 paired valid lying
  starts (excluding drops after which any compared policy's pelvis is still more than 0.4\,m above the ground at takeover).
  Pre-push violation: pushed trials whose heading or root velocity already leaves the recovery tolerances between
  1\,s and the push onset. Median time includes all trials in which the robot got up before the window ended. Bold: best value.
  Except for the median time, Ours differs significantly from both baselines in every row (paired, 95\,\%).}
\end{table}

\begin{figure}[!tbp]
  \centering
  \includegraphics[width=\columnwidth]{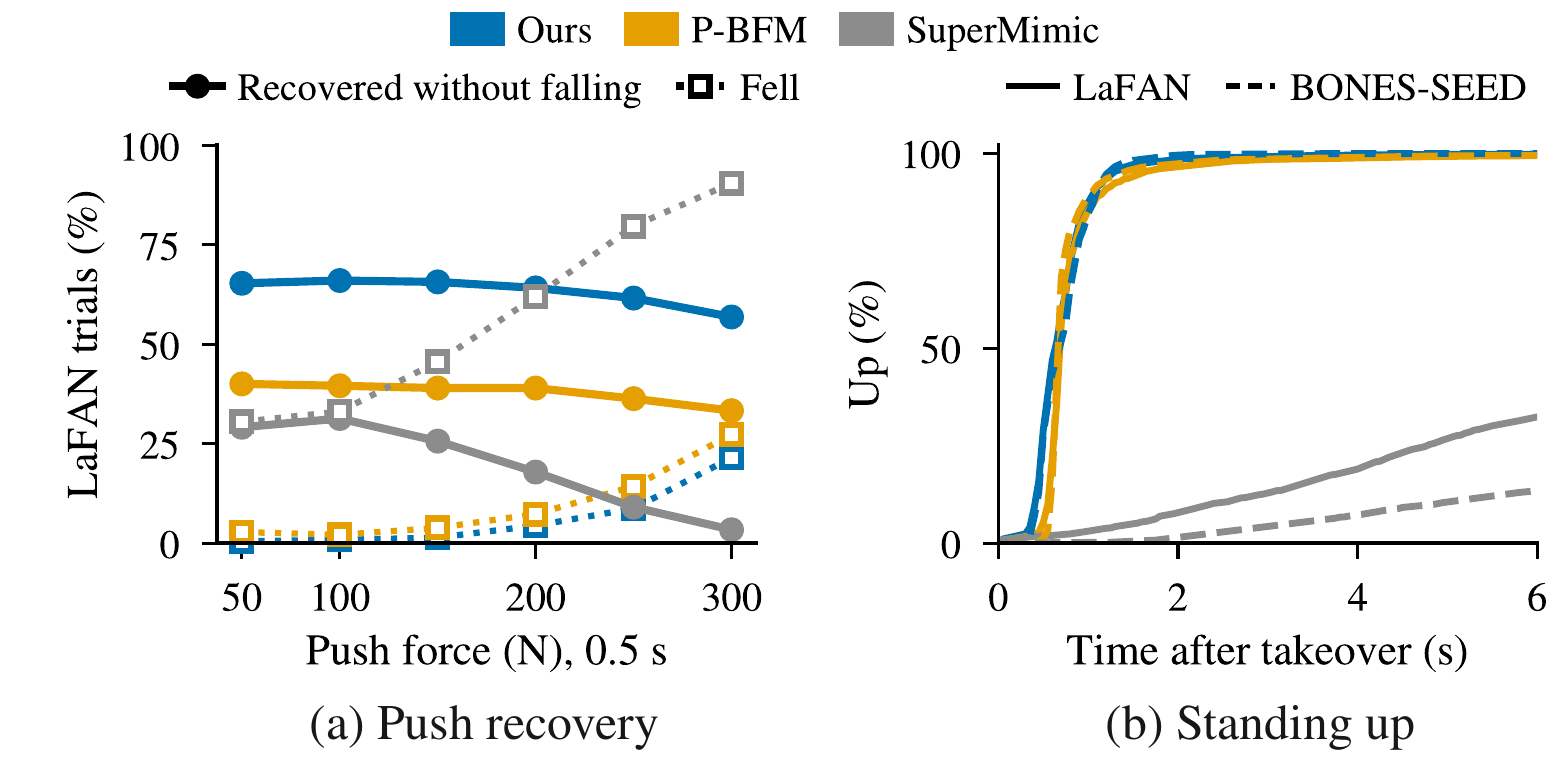}
  \caption{Recovery. (a) Each LaFAN motion receives a 0.5\,s push (862 paired trials per force).
  Filled circles show recovery within 5\,s after the push, with no fall during the 10\,s trial.
  Open squares show the fraction with a fall. (b) Cumulative fraction of lying starts that have reached upright by the indicated time after
  policy takeover. Event time is the start of the first continuous second within the pelvis height and tilt
  tolerances. In (b), solid lines show LaFAN and dashed lines show BONES-SEED.}
  \label{fig:recovery}
\end{figure}

Our policy recovers within 5\,s of the push in 66.4\,\% of LaFAN trials and 82.3\,\% of BONES-SEED trials.
The corresponding rates for P-BFM are 40.2\,\% and 78.1\,\% (Table~\ref{tab:push}).
Under 0.5\,s pushes of 50 to 300\,N on every LaFAN motion (Fig.~\ref{fig:recovery}a), falls rise with the force
(Ours 0.5 to 21.5\,\%, P-BFM 2.8 to 27.3\,\%, SuperMimic 30.5 to 90.5\,\%), and the share of trials that recover within
5\,s without falling decreases from 65.3\,\% at 50\,N to 56.8\,\% at 300\,N for our policy and from 40.0 to
33.3\,\% for P-BFM (Table~\ref{tab:force}). On LaFAN, our policy's RR@5s ranges from 65.5\,\% to 67.9\,\%
across push forces. At 300\,N, a fall and recovery within 5\,s are both recorded in 11.0\,\% of trials for our policy
and 8.4\,\% for P-BFM.

We train the policy to get up by continuing episodes after falls and sampling fallen or off-reference starting states
(Sec.~\ref{sec:falls}). We evaluate stand-up recovery from lying starts using P-BFM's evaluator. The first pose of the
reference window is turned by $90^\circ$ about the forward axis and released 0.5\,m above the terrain. The evaluator
commands the default pose for 1.5\,s while the robot lands, and the policy then has the rest of the window.
LaFAN lying starts in Table~\ref{tab:push} cover flat ground, rough
terrain, and stair descents (difficulty levels 6--10). Our policy and P-BFM both get up within 5\,s in about 99\,\% of the trials on each dataset; by 2\,s, 98.5\,\% of our LaFAN
trials have reached upright, compared with 96.7\,\% for P-BFM and 7.9\,\% for SuperMimic
(Fig.~\ref{fig:recovery}b). In our ablation (Sec.~\ref{sec:ablations}), a teacher whose training episodes end at falls
and never start from a fallen pose stands up within 5\,s from 55.9\,\% of lying starts, against at least 99.3\,\% for
all others. SuperMimic, whose episodes end at falls,
gets up within 5\,s in 26.8\,\% of the LaFAN and 10.5\,\% of the BONES-SEED lying starts (LaFAN median among recoveries, 4.1\,s), and recovers
from 23.3\,\% of the LaFAN pushes.

\subsection{Actuator Randomization}
\label{sec:robustness}

\begin{table}[!tbp]
  \centering
  \caption{LaFAN results with and without actuator randomization.}
  \label{tab:dr}
  \setlength{\tabcolsep}{0pt}
  \begin{tabular*}{\columnwidth}{@{\extracolsep{\fill}}lcccccc@{}}
    \toprule
    & \multicolumn{3}{c}{Nominal} & \multicolumn{3}{c}{Randomized} \\
    \cmidrule(lr){2-4}\cmidrule(l){5-7}
    Metric & Ours & P-BFM & SM & Ours & P-BFM & SM \\
    \midrule
    Success (\%) $\uparrow$ & \textbf{95.6} & 87.7 & 62.8 & \textbf{94.0} & 81.0 & 49.8 \\
    Falls (\%) $\downarrow$ & \textbf{0.7} & 2.2 & 26.8 & \textbf{1.0} & 3.2 & 38.5 \\
    MPJPE-L (mm) $\downarrow$ & \textbf{44.2} & 62.3 & 103.9 & \textbf{46.1} & 71.6 & 138.0 \\
    Vel.\ error (m/s) $\downarrow$ & \textbf{0.153} & 0.258 & 0.415 & \textbf{0.178} & 0.281 & 0.561 \\
    RR@5s (\%) $\uparrow$ & \textbf{66.4} & 40.2 & 23.3 & \textbf{58.8} & 27.0 & 10.5 \\
    \bottomrule
  \end{tabular*}
  \tablenote{SM: SuperMimic. Nominal: same trials without randomization. Randomized: each joint's PD gains scaled by
  $\mathcal{U}(0.75, 1.25)$, actions delayed by 0--40\,ms, and torque noise up to 10\,\% of the limit added
  at each physics step. All policies share the same random draws. Same trials as the LaFAN columns of
  Tables~\ref{tab:tracking} and~\ref{tab:push}, with every family except flat ground at difficulty levels 6--10:
  12{,}628 tracking and 5{,}172 push trials (0.5\,s, 50--300\,N). Bold: best value under each
  condition; Ours is significantly better than both baselines in every row (paired, 95\,\%).}
\end{table}

To evaluate robustness to sim-to-real actuation mismatch, we perturb PD gains, action latency, and joint torques across all LaFAN tracking and push trials (Table~\ref{tab:dr}).
P-BFM's tracking success and RR@5s drop by 6.7 and 13.2 percentage points, respectively. For our policy, the drops
are 1.6 and 7.6 points. The gap to P-BFM widens from 7.9 to 13.0\,pp in success and from 26.2 to 31.8\,pp in RR@5s.
SuperMimic loses 13.0\,pp of success and 12.8\,pp of RR@5s. Table~\ref{tab:difficulty_grid} breaks down
tracking success under both actuator conditions by terrain family and difficulty.

\subsection{Contact Head}
\label{sec:contacthead}

\begin{table}[!tbp]
  \centering
  \caption{Contact load and gait gradients in a height-map teacher.}
  \label{tab:contacthead}
  \setlength{\tabcolsep}{0pt}
  \begin{tabular*}{\columnwidth}{@{\extracolsep{\fill}}lccccc@{}}
    \toprule
    Load & AUROC $\uparrow$ & Acc. $\uparrow$ & ECE $\downarrow$ & Grad.\ cosine $\uparrow$ & Timing $\uparrow$ \\
    \midrule
    Contact head $\lambda_f$ & \textbf{0.998} & \textbf{0.983} & \textbf{0.008} & \textbf{0.48} (0.82) & \textbf{2.5} \\
    Geometric contact        & 0.980 & 0.902 & 0.171 & 0.10 (0.56) & 1.0 \\
    \midrule
    Head, w/o link gradient  & \multicolumn{3}{c}{same prediction} & 0.12 (0.64) & 2.4 \\
    \bottomrule
  \end{tabular*}
  \tablenote{Evaluated on the height-map teacher from which our depth-image student is distilled, and its world
  model, at imagined step 16: AUROC, accuracy and expected calibration error (ECE) compare 32{,}768 foot observations
  against simulator labels ($F_z>1$\,N) under full randomization. Gradient cosine and sign agreement (parentheses)
  compare predicted changes of the two affine gait terms~\eqref{eq:gait} with simulated changes under paired action
  perturbations. Timing is the fraction of gait gradient magnitude within one step of a simulator contact switch
  divided by the fraction of steps in that window (95\,\% intervals 2.36--2.74 for the head and 0.98--1.05
  for geometry). The last row detaches the link gradient (outputs of the terrain geometry $\Phi$ held constant in the backward pass) in the same paired probe.}
\end{table}

\begin{table*}[!t]
  \centering
  \caption{Ablations of the method's components.}
  \label{tab:ablation}
  \footnotesize
  \setlength{\tabcolsep}{0pt}
  \begin{tabular*}{\textwidth}{@{\extracolsep{\fill}}lccccccccc@{}}
    \toprule
    & \multicolumn{4}{c}{Tracking} & \multicolumn{2}{c}{Steps} & \multicolumn{2}{c}{Push} & Lying \\
    \cmidrule(lr){2-5} \cmidrule(lr){6-7} \cmidrule(lr){8-9} \cmidrule(l){10-10}
    & Succ. $\uparrow$ & Stairs $\uparrow$ & Falls $\downarrow$ & MPJPE-L $\downarrow$
    & Whole $\uparrow$ & Stairs $\uparrow$ & RR@3s $\uparrow$ & RR@5s $\uparrow$ & Up within 5\,s $\uparrow$ \\
    \midrule
    Full (height-map teacher) & \textbf{96.2} & \textbf{93.5} & \textbf{0.5} & \textbf{44.7} & \textbf{77.7} & \textbf{78.1} & \textbf{55.7} & \textbf{64.7} & \textbf{99.4} \\
    \midrule
    w/o planar gradient & 91.5 & 88.9 & 1.2 & 52.7 & 64.6 & 60.9 & 48.6 & 59.4 & 99.3 \\
    w/o relief & 88.0 & 80.3 & 2.1 & 57.9 & 68.2 & 65.7 & 47.1 & 59.1 & 99.3 \\
    \midrule
    w/o link gradient & 84.3 & 80.0 & 3.4 & 76.5 & 66.9 & 64.0 & 18.9 & 30.1 & 99.3 \\
    Geometric contact, detached & 91.7 & 88.5 & 1.1 & 56.5 & 68.7 & 66.9 & 50.7 & 60.1 & \textbf{99.4} \\
    Contact head, detached & 91.1 & 87.1 & 1.0 & 53.0 & 70.8 & 69.4 & 51.6 & 60.5 & 99.3 \\
    \midrule
    Terminate at falls & 92.9 & 89.2 & 2.2 & 54.2 & 70.1 & 67.9 & 42.0 & 53.4 & 55.9 \\
    \bottomrule
  \end{tabular*}
  \tablenote{Full is the converged height-map teacher used to train our depth-image student (Table~\ref{tab:modelfree}). Each other row is a height-map teacher trained from
  scratch with one component removed or replaced, evaluated on the same LaFAN motions and terrain levels (every family except
  flat ground at levels 6--10): 12{,}628 tracking trials and 5{,}172 pushes (50--300\,N for 0.5\,s). Tracking reports
  success overall and on stairs, falls (\%), and MPJPE-L (mm). The step metrics give whole-sole support across height
  changes overall and on stairs (\%). Recovery reports the percentage of pushed trials in which the robot recovers within 3 or
  5\,s of the push, and the percentage of valid lying starts from which it stands within 5\,s (excluding drops after which
  the pelvis is still more than 0.4\,m above the ground at takeover). Detached blocks the policy gradient through the contact
  load of the imagined gait reward, which is read from the contact head or from a geometric estimate based on sole height and
  speed. Bold: best value in each column.}
\end{table*}

The contact head estimates whether each foot carries more than 1\,N. Its expected calibration
error~\cite{guo} is 0.001, 0.002, 0.003 and 0.008 at imagined steps 1, 4, 8 and 16. At step 16, the geometric
contact estimate has an error of 0.171 on the same predicted states (Table~\ref{tab:contacthead}). Over 16 steps,
differentiating the two affine gait terms through the head gives a cosine of 0.48 with the simulated reward changes and
82\,\% sign agreement. Geometric contact gives 0.10 and 56\,\%, respectively.

With the contact head, the share of total gait-gradient magnitude within one step of a simulated touchdown or lift-off
is 2.5 times the share of rollout steps in those windows. The ratio is 1.0 with geometric contact
(Table~\ref{tab:contacthead}).
Detaching the link gradient leaves contact predictions unchanged
and reduces the 16-step gradient cosine from 0.48 to 0.12 (0.41 to 0.11 over eight steps); timing concentration is
2.4 without the link gradient and 2.5 with it. Thus the contact head localizes the signal near physical transitions, and the link
gradient improves its alignment with the simulator.

\subsection{Ablations}
\label{sec:ablations}

\begin{figure}[!tbp]
  \centering
  \includegraphics[width=\columnwidth]{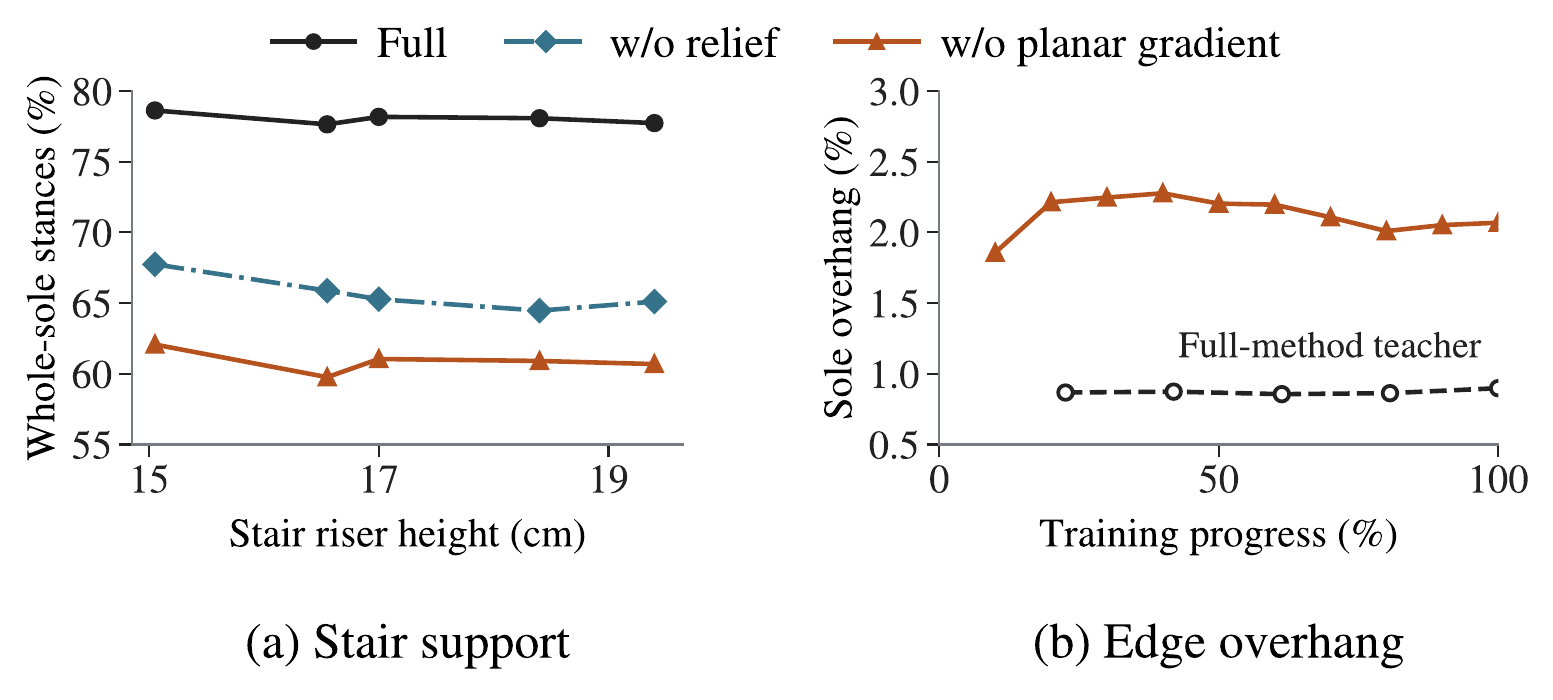}
  \caption{Foot placement on stairs. (a) Whole-sole support at five stair riser heights for the full height-map teacher
  in Table~\ref{tab:ablation} and two ablated teachers. For steps with a height change greater than 5\,cm, we count a
  stance as whole-sole support when at least 90\,\% of the sole rests on one tread. (b) Mean sole overhang during
  stair descent for the full teacher and the teacher trained without the planar foothold gradient. Each point averages
  1{,}500 training iterations. The last window ends at the checkpoint evaluated in~(a).}
  \label{fig:abl_foothold}
\end{figure}

Each ablation removes or replaces one component of the method: the planar foothold gradient and the
relief-adaptive tolerances of the objective, the link gradient and the gradient through the calibrated contact
probability of the world model, and non-terminating fall recovery. We train six height-map teachers from scratch with
identical training settings, one for each component and two for the contact gradient. Table~\ref{tab:ablation} compares
the six ablated height-map teachers with the converged height-map teacher on the same LaFAN motions and terrain levels.
In Table~\ref{tab:ablation} and Fig.~\ref{fig:abl_foothold}, the full teacher is the height-map teacher used to train
the deployed depth-image student. Table~\ref{tab:abl_gait} uses the full teacher trained alongside the ablated teachers.

\begin{table}[!tbp]
  \centering
  \caption{Simulator gait by contact load used in imagination.}
  \label{tab:abl_gait}
  \footnotesize
  \setlength{\tabcolsep}{0pt}
  \begin{tabular*}{\columnwidth}{@{\extracolsep{\fill}}lcccc@{}}
  \toprule
  & \multicolumn{2}{c}{Gait reward/s $\uparrow$} & \multicolumn{2}{c}{Stance-phase lift-offs/s $\downarrow$} \\
  \cmidrule(lr){2-3}\cmidrule(l){4-5}
  Contact load & Early & Late & Early & Late \\
  \midrule
  Contact head & $\mathbf{-0.10}$ & $\mathbf{0.25}$ & $\mathbf{0.63}$ & $\mathbf{0.34}$ \\
  \midrule
  Contact head, detached & $-0.38$ & $-0.12$ & $0.89$ & $0.73$ \\
  Geometric contact, detached & $-0.44$ & $-0.25$ & $0.96$ & $0.97$ \\
  \bottomrule
\end{tabular*}

  \tablenote{Early and late average the opening and final training windows. All runs are scored with simulator
  contact labels. A stance-phase lift-off is a loss of foot contact while the reference still prescribes support.
  Contact head uses the model's contact probability; its first row is the full-method teacher of the ablation suite.
  Geometric contact uses a load estimate from sole height and speed. Detached blocks the policy gradient through the
  contact load. Bold: best value in each column.}
\end{table}

\paragraph{Foothold objective} On stairs, whole-sole support was 78.1\,\% for the full teacher and 60.9\,\% for
the teacher trained without the planar foothold gradient (Table~\ref{tab:ablation}). The latter had the lowest support
of the three teachers at all five riser heights (Fig.~\ref{fig:abl_foothold}a), even though it had the lowest MPJPE-L
among the six ablated teachers (52.7\,mm). During stair descent, mean sole overhang in the final training window was
0.9\,\% for the full teacher and 2.1\,\% for the teacher without the gradient (Fig.~\ref{fig:abl_foothold}b).

Fixing terrain relief at $\rho=0$ applies flat-ground tracking tolerances on every terrain. Tracking success is
80.3\,\% on stairs and 88.0\,\% overall. The planar foothold, contact, and fall-recovery ablations reach
87.1--89.2\,\% on stairs and 91.1--92.9\,\% overall. MPJPE-L is 57.9\,mm with fixed tolerances and
52.7--56.5\,mm in those four ablations.

\paragraph{World model} Removing the link gradient, which flows through the link kinematics in the model inputs,
gives the weakest teacher on every tracking and push metric: 84.3\,\% success, 80.0\,\% stair success, 76.5\,mm
MPJPE-L, and 30.1\,\% push recovery at 5\,s, against 88.0--92.9\,\%, 80.3--89.2\,\%, 52.7--57.9\,mm, and
53.4--60.5\,\% for the other ablated teachers.

The two contact variants keep the link gradient but block the policy gradient through the contact load of the imagined
gait reward, read either from the contact head or from a geometric estimate based on sole height and speed.
Table~\ref{tab:abl_gait} measures the resulting gait directly in simulator rollouts during training. In the final training
window, the gait reward is 0.25 per second with the contact head, $-0.12$ with the detached contact head, and $-0.25$
with detached geometric contact. In the same window, stance-phase lift-offs occur 0.34 times per second with the
contact head, 0.73 with the detached contact head, and 0.97 with detached geometric contact.

\paragraph{Fall recovery} The termination variant ends an episode when the robot falls and disables both
deliberately fallen simulator starts and off-reference starts for imagined rollouts. With these changes,
55.9\,\% of lying starts lead to standing within 5\,s, compared with at least 99.3\,\% for every other row of
Table~\ref{tab:ablation}. Push recovery at 5\,s is 53.4\,\%, compared with 59.1--60.5\,\% for the planar foothold,
relief, and contact ablations. The termination variant falls in 2.2\,\% of tracking trials, compared with
1.0--1.2\,\% for the planar foothold and contact ablations. Its tracking success is 92.9\,\%, the highest among the
six ablated teachers. Training through falls and from fallen or off-reference starts thus improves both stand-up and
push recovery.

Appendix~\ref{app:abl20k} further compares the height-map teacher from which our depth-image student is distilled
against a model-free height-map baseline with the same observation and architecture (Table~\ref{tab:modelfree}), showing consistent gains across all
tracking, foothold, and recovery metrics.

\FloatBarrier
\section{Conclusion}
\label{sec:conclusion}
Combining accurate whole-body motion tracking with broad generalization across complex terrain remains a central
challenge for humanoid control. This work provides evidence that one barrier to first-order whole-body tracking from
unpaired flat-ground references is missing or inaccurate terrain- and contact-related gradients---vanishing planar
gradients at terrain edges, biased geometric contact proxies in imagination, and severed kinematic paths between actions and
terrain-relative geometry. Guided by this hypothesis, we trained the controller through a terrain-grounded differentiable world model
and explicitly constructed these gradient pathways via a terrain-relative objective, planar foothold
gradients, differentiable terrain geometry, and calibrated contact modeling. Trained solely on flat-ground
motions, our controller outperforms prior methods in tracking accuracy, foothold quality, and robustness, while
gradient-alignment tests and backward-only ablations support the gradient hypothesis. Relying only on onboard
depth sensing, it enables a physical humanoid robot to perform everyday motions such as walking, running, and
dancing, as well as highly dynamic skills such as forward rolls and flips, on diverse indoor and outdoor terrains, opening a path toward general-purpose humanoid control from unpaired human motion data.

\FloatBarrier
\bibliographystyle{unsrtnat}
\bibliography{references}
\clearpage
\appendices
\raggedbottom

\section{Implementation Details}
\label{app:impl}

This appendix provides the exact reward formulas, thresholds, sampling ratios, and network specifications summarized in
Sec.~\ref{sec:method}.

\par\smallskip\noindent\textbf{Terrain-relative tracking and gait regularization.}
Local terrain relief $\rho \in [0, 1]$ maps the height range of the local map in front of the pelvis linearly from
3\,cm to 8\,cm. Leg and waist tracking kernels widen smoothly by a factor of $1 + 3\rho$, and the velocity tracking term
permits slowing down by up to $0.6\rho$ of the reference speed without running ahead or drifting sideways. Foot height
is measured above the highest ground under the sole and at 0.08\,s and 0.16\,s along its near-term path. In the gait
terms~\eqref{eq:gait}, the reference stance mask $P_f$ excludes eight frames before lift-off. A third, non-affine
regularizer penalizes unintended foot taps,
\begin{equation}
  r_{\text{tap}} = -\sum_f m_f\,[\,|\Delta\lambda_f| - 0.1\,]_+/0.9,
\end{equation}
where $\Delta\lambda_f$ is the single-step change in contact load and $m_f$ marks lift-offs or touchdowns more than four frames
away from reference contact switches. All gait terms are disabled while the reference lies, sits, kneels, or passes
through inverted poses during acrobatic motions.

\par\smallskip\noindent\textbf{Foothold cut-off computation.}
In~\eqref{eq:foothold}, $\eta_f$ indicates a sole descending within 4\,cm of the ground. On the $5\times3$ sole grid,
any height step above 3\,cm between neighboring points splits a grid line, and all points outside the longest
contiguous segment count toward the cut-off fraction $\kappa_f$.

\par\smallskip\noindent\textbf{World-model fitting and imagination.}
The world model integrates predicted velocity increments over four 5\,ms physics substeps per 50\,Hz control step,
taking a $5\times3$ sole grid per foot and a $17\times11$ local height grid around the pelvis. The fitting loss
in~\eqref{eq:wmloss} uses predictions over $k=8$ steps, with weights $w_{\text{vel}} = 0.05$ and $w_{\text{con}} = 0.1$.
The binary label $c_j^b$ indicates vertical terrain force exceeding 1\,N, with body weights $w_b = 1.5$ for feet and wrists
($1$ otherwise). Imagined rollouts in~\eqref{eq:objective} span $H=16$ steps with failure weight $w_d = 4$, and the
multi-head critic assigns one value head per reward group plus one for failure.

\par\smallskip\noindent\textbf{Fall recovery and off-reference sampling.}
We define the smooth off-reference gate as
\begin{equation}
  o_t = \sigma\!\Big(\frac{\max(e_h/0.25,\; e_\theta/\theta_{\max}) - 1}{0.05}\Big),
  \label{eq:off}
\end{equation}
where $e_h$ is the pelvis-height error above support, $e_\theta$ is the larger tilt error of torso and pelvis (a trunk
within 0.2\,m of the ground during standing references also counts), and $\theta_{\max}$ is the relief-widened tilt
threshold. Writing $r_{\text{track}} = \sum_{k\notin\mathcal{K}} w_k r_k$ and $r_{\text{reg}} = \sum_{k\in\mathcal{K}} w_k r_k$,
the step reward blends tracking into recovery via
\begin{equation}
  \begin{aligned}
    r_t &= \Delta t\big((1-o_t)\,r_{\text{track}} + r_{\text{reg}}\big) \\
        &\quad + \Delta t\,w_{\text{rec}}\,o_t\,r_{\text{rec}} - \lambda_{o}\,[o_t - o_{t-1}]_+,
  \end{aligned}
  \label{eq:falls}
\end{equation}
where $\mathcal{K}$ holds action-smoothness and joint-limit terms, $\lambda_o = 4$ applies a one-time fall penalty, and
the dense stand-up recovery cost
$r_{\text{rec}} = -\big(\beta + (1-\beta)(\min(e_h/h_0, 1) + e_\theta/2)/2\big)$
($\beta = 0.4$, $h_0 = 0.7$\,m, $w_{\text{rec}} = 8$) directs the policy back toward standing up. Episodes terminate only
if the robot drifts more than 2.5\,m from the re-anchored path or stays off the reference for more than 5\,s. During
training, 10\,\% of simulated episodes start off the reference, 30\,\% of world-model fitting windows begin after falls,
and 10\,\% of imagined rollouts start from off-reference replay states.

\par\smallskip\noindent\textbf{Architecture, distillation, and randomization.}
The controller runs at 50\,Hz with four 5\,ms physics substeps, outputting PD joint position targets $a_t \in \R^{29}$.
The privileged height-map teacher fuses three input branches into an MLP with residual connections: a 256-dimensional normalized embedding of ten
future reference frames (with current proprioception, reference commands, and a detached base-velocity estimate), a
ten-frame proprioceptive-action history, and a convolutional-recurrent encoder over ten $17\times11$ height maps;
sensor noise is applied consistently across real rollouts, replay, and imagination. The depth-image student replaces the
height-map encoder with a frame CNN and recurrent layer over ten $18\times32$ depth images spaced five control steps
apart, keeping the teacher's reference and history encoders, the MLP with residual connections, and velocity estimator. During DAgger
distillation, the student matches the teacher's exact-state actions, terrain latent, and base velocity; during
world-model fine-tuning, per-episode physical, actuator, and camera randomization (timing errors, missing pixels, and
mount-pitch perturbations) is applied.

\par\smallskip\noindent\textbf{Real-world depth preprocessing.}
We sample the RealSense D435i depth measurements on the $18\times32$ ray grid used during training.
Depth along the optical axis is capped at 2.5\,m. Invalid samples are assigned this upper limit, and the
resulting values are normalized to $[0,1]$ for the depth encoder. The policy reads a history of ten depth
frames spaced five control steps apart (100\,ms at the 50\,Hz control rate).

\section{Comparison with a Model-Free Height-Map Baseline}
\label{app:abl20k}

To compare world-model training against model-free optimization under the same privileged terrain input,
Table~\ref{tab:modelfree} pairs the height-map teacher from which our depth-image student is distilled with a model-free
height-map baseline sharing the same $17\times11$ height-map observation and policy architecture.
On LaFAN, the height-map teacher raises tracking success from 83.3 to 96.2\,\%, cuts falls from 6.3 to 0.5\,\%, lowers
MPJPE-L by 34\,\% (67.7 to 44.7\,mm), increases push recovery at 5\,s from 40.6 to 64.7\,\%, and improves whole-sole
support across height changes from 62.3 to 77.7\,\%. Consistent gains hold on the unseen BONES-SEED test set across
every metric, including success (98.0 vs.\ 95.1\,\%), MPJPE-L (40.6 vs.\ 52.5\,mm), push recovery (81.3 vs.\ 72.1\,\%),
and whole-sole support (79.7 vs.\ 60.0\,\%).

\begin{table}[!tbp]
  \centering
  \caption{Comparison with a model-free height-map baseline.}
  \label{tab:modelfree}
  \footnotesize
  \setlength{\tabcolsep}{0pt}
  \renewcommand{\arraystretch}{1.02}
  \begin{tabular*}{\columnwidth}{@{\extracolsep{\fill}}lcc@{}}
    \toprule
    Metric & LaFAN & BONES-SEED test \\
    \midrule
    Success (\%) $\uparrow$             & \textbf{96.2} / 83.3 & \textbf{98.0} / 95.1 \\
    Falls (\%) $\downarrow$             & \textbf{0.5} / 6.3   & \textbf{0.2} / 1.1 \\
    MPJPE-L (mm) $\downarrow$           & \textbf{44.7} / 67.7 & \textbf{40.6} / 52.5 \\
    RR@5s (\%) $\uparrow$               & \textbf{64.7} / 40.6 & \textbf{81.3} / 72.1 \\
    Whole sole at height changes (\%) $\uparrow$ & \textbf{77.7} / 62.3 & \textbf{79.7} / 60.0 \\
    Up within 5\,s (\%) $\uparrow$      & \textbf{99.4} / 97.2 & \textbf{99.9} / 98.4 \\
    \bottomrule
  \end{tabular*}
  \tablenote{Values are the height-map teacher of our depth-image student / the model-free height-map baseline over paired trials of the protocols
    in Sec.~\ref{sec:protocol} (12{,}628 / 77{,}098 tracking, 5{,}172 / 16{,}212 push, 7{,}216 / 44{,}056 step-foothold,
    and the paired lying starts on LaFAN / BONES-SEED). Bold: best value; every difference is significant at 95\,\% confidence
    (paired).}
\end{table}

\section{SuperMimic Baseline}
\label{app:supermimic}

\noindent\textbf{Training.}
We use the official SuperMimic implementation~\cite{supermimic} unchanged in its rewards, observations, network and
world model, with the blind actor input of its paper (ten steps of proprioception) and 4{,}096 environments. It is
first trained on our 40 LaFAN clips on flat ground to convergence, and then on the seven evaluation terrain families
plus the combined stair-and-slope course used in our training with the same difficulty levels.
Terrain training ran until plateauing, and we evaluate the checkpoint with the highest terrain success under
SuperMimic's native protocol (81.6\,\%, flat ground 97.5\,\%, stairs down 47.5\,\%).

\par\smallskip\noindent\textbf{Evaluation.}
All policies use the same robot, terrain, trial schedule, and metrics. We reconstruct SuperMimic's
proprioceptive history and ten reference frames (spaced five steps apart) from the simulator state and reference.
Each frame gives joint positions, joint velocities, and reference pelvis orientation relative to the robot.
Joint targets use SuperMimic's own PD gains, action scales, default pose, armature, and torque limits, with raw action
targets clipped to $\pm 5$ for safety during evaluation.

\section{Evaluation Protocol and Aggregate Results}
\label{app:testset}

\noindent\textbf{Training and test separation.}
All BONES-SEED test clips are held out from training for all three policies.
P-BFM and SuperMimic train on LaFAN. Our training set comprises 40 LaFAN clips, one separate
BONES-SEED walking clip, and three acrobatic clips (backflip, forward roll, and cartwheel).

\par\smallskip\noindent\textbf{Uncertainty across motions.}
We resampled source clips with replacement within each dataset, retaining all paired trials
for each selected clip. Across 10{,}000 bootstrap replicates, the 95\,\% percentile interval
for our trial-weighted success-rate advantage over P-BFM was 4.2--11.9 percentage points on
LaFAN and 0.55--1.02 points on BONES-SEED.

\begin{table}[!tbp]
  \centering
  \caption{Tracking, support, and recovery.}
  \label{tab:summary}
  \footnotesize
  \setlength{\tabcolsep}{0pt}
  \renewcommand{\arraystretch}{1.02}
  \begin{tabular*}{\columnwidth}{@{\extracolsep{\fill}}lccc@{}}
    \toprule
    Metric & Ours & P-BFM & SM \\
    \midrule
    \multicolumn{4}{@{}l}{\emph{LaFAN}} \\
    Success (\%) $\uparrow$             & \textbf{95.6} & 87.7 & 62.8 \\
    MPJPE-L (mm) $\downarrow$           & \textbf{44.2} & 62.3 & 103.9 \\
    Success, stairs (\%) $\uparrow$     & \textbf{92.0} & 84.1 & 26.1 \\
    Whole sole at height changes (\%) $\uparrow$ & \textbf{75.9} & 65.3 & 56.3 \\
    RR@5s (\%) $\uparrow$               & \textbf{66.4} & 40.2 & 23.3 \\
    Up within 5\,s (\%) $\uparrow$      & \textbf{99.7} & 99.1 & 26.8 \\
    Success, randomized (\%) $\uparrow$ & \textbf{94.0} & 81.0 & 49.8 \\
    RR@5s, randomized (\%) $\uparrow$   & \textbf{58.8} & 27.0 & 10.5 \\
    \midrule
    \multicolumn{4}{@{}l}{\emph{BONES-SEED test set}} \\
    Success (\%) $\uparrow$             & \textbf{98.1} & 97.3 & 87.7 \\
    MPJPE-L (mm) $\downarrow$           & \textbf{40.6} & 48.5 & 58.6 \\
    Success, stairs (\%) $\uparrow$     & \textbf{98.0} & 97.3 & 70.6 \\
    Whole sole at height changes (\%) $\uparrow$ & \textbf{76.9} & 60.0 & 56.3 \\
    RR@5s (\%) $\uparrow$               & \textbf{82.3} & 78.1 & 41.1 \\
    Up within 5\,s (\%) $\uparrow$      & \textbf{99.9} & 99.3 & 10.5 \\
    \bottomrule
  \end{tabular*}
  \tablenote{Paired trials (Sec.~\ref{sec:protocol}). SM: SuperMimic. Randomized: Table~\ref{tab:dr}. Bold: best value; Ours is significantly better than both baselines in every row at 95\,\% confidence.}
\end{table}

\begin{table}[!tbp]
  \centering
  \caption{LaFAN recovery from 0.5\,s pushes of increasing force.}
  \label{tab:force}
  \footnotesize
  \setlength{\tabcolsep}{0pt}
  \renewcommand{\arraystretch}{1.08}
  \begin{tabular*}{\columnwidth}{@{\extracolsep{\fill}}lccc@{}}
    \toprule
    Force & RR@5s (\%) $\uparrow$ & Falls (\%) $\downarrow$ & No fall, RR@5s (\%) $\uparrow$ \\
    \midrule
    50\,N & \textbf{65.5} / 40.3 / 30.0 & \textbf{0.5} / 2.8 / 30.5 & \textbf{65.3} / 40.0 / 29.1 \\
    100\,N & \textbf{66.5} / 40.3 / 32.5 & \textbf{0.8} / 2.1 / 33.1 & \textbf{66.0} / 39.6 / 31.3 \\
    150\,N & \textbf{66.4} / 39.4 / 27.4 & \textbf{1.4} / 3.8 / 45.6 & \textbf{65.7} / 39.0 / 25.6 \\
    200\,N & \textbf{66.1} / 40.5 / 21.7 & \textbf{4.4} / 7.3 / 61.9 & \textbf{64.2} / 39.0 / 17.9 \\
    250\,N & \textbf{66.1} / 39.1 / 15.0 & \textbf{8.7} / 14.3 / 79.7 & \textbf{61.6} / 36.3 / 9.0 \\
    300\,N & \textbf{67.9} / 41.6 / 13.1 & \textbf{21.5} / 27.3 / 90.5 & \textbf{56.8} / 33.3 / 3.4 \\
    \bottomrule
  \end{tabular*}
  \tablenote{Entries give Ours / P-BFM / SuperMimic over 862 paired trials per force: a horizontal force on the
  pelvis from 2.0 to 2.5\,s in every full LaFAN window, on all seven terrain families. RR@5s is counted from the end
  of the push. No fall, RR@5s: recovered within 5\,s and no fall in the window. Every difference between Ours and
  either baseline is significant at 95\,\% confidence (paired). Bold: best value.}
\end{table}

\begin{samepage}
\noindent\textbf{Aggregate results.}
Table~\ref{tab:summary} summarizes the main results, and Table~\ref{tab:force} breaks push recovery down by
push force.\par
\nopagebreak

\section{Detailed Tracking Results}
\label{app:tables}

Table~\ref{tab:terrain} breaks down tracking performance by terrain family. Table~\ref{tab:sr_rule} shows how
success rates vary with the required fraction of tracked frames. Table~\ref{tab:difficulty_grid} reports LaFAN success by
terrain difficulty with and without actuator randomization. With randomization on the steepest stairs (19.5\,cm up,
19.3\,cm down), our policy succeeds in 89.0\,\% of ascents and 88.2\,\% of descents, versus 76.6\,\% and
76.9\,\% for P-BFM. Table~\ref{tab:full} gives detailed paired tracking metrics.\par
\end{samepage}

\begin{table*}[!p]
  \centering
  \caption{Tracking performance by terrain family.}
  \label{tab:terrain}
  \footnotesize
  \setlength{\tabcolsep}{0pt}
  \renewcommand{\arraystretch}{1.02}
  \begin{tabular*}{\textwidth}{@{\extracolsep{\fill}}lcccc@{}}
    \toprule
    Terrain & Success (\%) $\uparrow$ & Falls (\%) $\downarrow$ & MPJPE-L (mm) $\downarrow$ & Velocity error (m/s) $\downarrow$ \\
    \midrule
    \multicolumn{5}{@{}l}{\emph{LaFAN}} \\
    Flat & \textbf{98.2} / 90.9 / 91.4 & \textbf{0.00} / 1.00 / 3.77 & \textbf{34.7} / 56.1 / 45.4 & \textbf{0.084} / 0.216 / 0.201 \\
    Rough & \textbf{97.5} / 89.7 / 85.2 & \textbf{0.17} / 1.39 / 9.15 & \textbf{37.1} / 58.7 / 55.5 & \textbf{0.100} / 0.231 / 0.242 \\
    Slopes & \textbf{97.2} / 90.1 / 81.5 & \textbf{0.06} / 1.39 / 10.81 & \textbf{37.1} / 58.4 / 68.4 & \textbf{0.108} / 0.228 / 0.299 \\
    Platforms & \textbf{96.7} / 88.3 / 68.2 & \textbf{0.17} / 2.16 / 20.29 & \textbf{44.0} / 62.7 / 89.1 & \textbf{0.161} / 0.255 / 0.376 \\
    Boxes & \textbf{95.6} / 86.7 / 61.4 & \textbf{0.78} / 2.94 / 24.28 & \textbf{44.3} / 65.3 / 105.9 & \textbf{0.156} / 0.259 / 0.428 \\
    Stairs up & \textbf{92.5} / 84.3 / 18.7 & \textbf{1.39} / 3.27 / 71.29 & \textbf{56.2} / 67.8 / 213.7 & \textbf{0.233} / 0.317 / 0.743 \\
    Stairs down & \textbf{91.4} / 83.9 / 33.4 & \textbf{2.11} / 3.27 / 48.06 & \textbf{56.0} / 67.2 / 149.2 & \textbf{0.232} / 0.304 / 0.614 \\
    \midrule
    \multicolumn{5}{@{}l}{\emph{BONES-SEED}} \\
    Flat & \textbf{98.3} / 97.5 / 97.9 & 0.15 / \textbf{0.11} / 0.77 & \textbf{37.0} / 45.8 / 42.2 & \textbf{0.069} / 0.132 / 0.151 \\
    Rough & \textbf{98.3} / 97.4 / 96.2 & \textbf{0.25} / 0.26 / 2.03 & \textbf{39.1} / 48.7 / 44.9 & \textbf{0.076} / 0.145 / 0.164 \\
    Slopes & \textbf{98.1} / 97.4 / 96.6 & \textbf{0.24} / 0.25 / 1.29 & \textbf{38.5} / 47.3 / 45.4 & \textbf{0.080} / 0.142 / 0.173 \\
    Platforms & \textbf{98.1} / 97.4 / 93.4 & 0.19 / \textbf{0.14} / 3.14 & \textbf{40.9} / 47.7 / 50.1 & \textbf{0.100} / 0.144 / 0.191 \\
    Boxes & \textbf{97.9} / 96.8 / 88.9 & \textbf{0.36} / 0.51 / 5.84 & \textbf{41.3} / 50.9 / 57.3 & \textbf{0.097} / 0.147 / 0.215 \\
    Stairs up & \textbf{98.0} / 97.2 / 64.8 & \textbf{0.26} / 0.38 / 28.69 & \textbf{44.0} / 50.3 / 100.5 & \textbf{0.123} / 0.173 / 0.318 \\
    Stairs down & \textbf{98.0} / 97.4 / 76.3 & 0.12 / \textbf{0.09} / 12.75 & \textbf{43.1} / 48.8 / 69.9 & \textbf{0.123} / 0.167 / 0.273 \\
    \bottomrule
  \end{tabular*}
  \tablenote{Values are Ours / P-BFM / SuperMimic (1{,}804 LaFAN and 11{,}014 BONES-SEED trials per family; best value \textbf{bolded}). Levels as in Table~\ref{tab:tracking}.}
\end{table*}

\begin{table*}[!p]
  \centering
  \caption{Tracking success as the required fraction of tracked frames increases.}
  \label{tab:sr_rule}
  \footnotesize
  \setlength{\tabcolsep}{0pt}
  \renewcommand{\arraystretch}{1.05}
  \begin{tabular*}{\textwidth}{@{\extracolsep{\fill}}lcccccccc@{}}
    \toprule
    & \multicolumn{4}{c}{LaFAN (12{,}628 trials)} & \multicolumn{4}{c}{BONES-SEED test set (77{,}098 trials)} \\
    \cmidrule(lr){2-5}\cmidrule(l){6-9}
    Rule & Ours & P-BFM & SuperMimic & Diff. & Ours & P-BFM & SuperMimic & Diff. \\
    \midrule
    No fall & \textbf{99.3} & 97.8 & 73.2 & $+1.5 \pm 0.3$ & \textbf{99.8} & \textbf{99.8} & 92.2 & $+0.02 \pm 0.04$ \\
    $\geq 80\,\%$ of frames & \textbf{97.3} & 94.2 & 68.6 & $+3.1 \pm 0.4$ & \textbf{99.3} & 99.1 & 90.4 & $+0.2 \pm 0.1$ \\
    $\geq 90\,\%$ of frames & \textbf{96.4} & 91.9 & 66.4 & $+4.6 \pm 0.5$ & \textbf{98.8} & 98.4 & 89.4 & $+0.4 \pm 0.1$ \\
    $\geq 95\,\%$ of frames (ours) & \textbf{95.6} & 87.7 & 62.8 & $+7.9 \pm 0.5$ & \textbf{98.1} & 97.3 & 87.7 & $+0.8 \pm 0.1$ \\
    $\geq 99\,\%$ of frames & \textbf{92.3} & 75.0 & 52.3 & $+17.4 \pm 0.7$ & \textbf{96.7} & 94.7 & 83.6 & $+2.0 \pm 0.1$ \\
    Every frame & \textbf{89.7} & 68.0 & 48.8 & $+21.7 \pm 0.8$ & \textbf{96.3} & 93.6 & 82.2 & $+2.6 \pm 0.2$ \\
    \bottomrule
  \end{tabular*}
  \tablenote{Success rates (\%) on the trials of Table~\ref{tab:tracking}. No fall: the window is completed without a
  fall. The other rows additionally require the three tolerances of Sec.~\ref{sec:protocol} in at least the given
  share of the evaluated frames and in at least 80\,\% of the frames of the final second; the main tables use
  95\,\%. Diff.: Ours minus P-BFM in percentage points, computed before rounding, with the paired 95\,\% interval half-width. Bold: highest
  value, including ties. Ours is significantly higher than both baselines at 95\,\% confidence in every row, except for No fall against P-BFM on the BONES-SEED test set.}
\end{table*}

\begin{table*}[!p]
  \centering
  \caption{LaFAN tracking success (\%) by terrain family and physical terrain geometry with and without actuator randomization.}
  \label{tab:difficulty_grid}
  \footnotesize
  \setlength{\tabcolsep}{0pt}
  \renewcommand{\arraystretch}{0.96}
  \begin{tabular*}{\textwidth}{@{\extracolsep{\fill}}lcccccc@{}}
    \toprule
    Terrain / Actuator & \multicolumn{5}{c}{Per-tile physical terrain geometry (increasing severity)} & All \\
    \midrule
    \textbf{Flat} \emph{(relief)} & \emph{0\,cm (split 1)} & \emph{0\,cm (split 2)} & \emph{0\,cm (split 3)} & \emph{0\,cm (split 4)} & \emph{0\,cm (split 5)} & \emph{0\,cm} \\
    \quad Nominal    & \textbf{98.3} / 90.1 / 90.7 & \textbf{98.7} / 92.2 / 94.1 & \textbf{98.1} / 93.5 / 92.1 & \textbf{98.1} / 91.1 / 88.9 & \textbf{98.0} / 87.3 / 90.8 & \textbf{98.2} / 90.9 / 91.4 \\
    \quad Randomized & \textbf{98.0} / 84.2 / 76.1 & \textbf{98.1} / 88.7 / 83.3 & \textbf{98.1} / 88.1 / 79.9 & \textbf{97.2} / 85.6 / 75.3 & \textbf{96.8} / 83.0 / 76.4 & \textbf{97.7} / 86.0 / 78.3 \\
    \addlinespace[2.5pt]
    \textbf{Rough} \emph{(peak--peak)} & \emph{3.7\,cm} & \emph{4.1\,cm} & \emph{4.7\,cm} & \emph{4.5\,cm} & \emph{5.0\,cm} & \emph{3.7--5.0\,cm} \\
    \quad Nominal    & \textbf{96.4} / 89.4 / 85.2 & \textbf{97.0} / 89.1 / 85.0 & \textbf{98.6} / 90.0 / 87.3 & \textbf{97.8} / 90.2 / 84.3 & \textbf{97.4} / 89.7 / 84.2 & \textbf{97.5} / 89.7 / 85.2 \\
    \quad Randomized & \textbf{95.3} / 83.6 / 74.9 & \textbf{95.1} / 82.8 / 71.6 & \textbf{97.5} / 85.3 / 74.5 & \textbf{97.3} / 83.7 / 73.2 & \textbf{96.6} / 83.7 / 72.5 & \textbf{96.3} / 83.8 / 73.3 \\
    \addlinespace[2.5pt]
    \textbf{Slopes} \emph{(incline)} & \emph{6.4$^\circ$} & \emph{7.0$^\circ$} & \emph{7.8$^\circ$} & \emph{9.6$^\circ$} & \emph{10.2$^\circ$} & \emph{6.4--10.2$^\circ$} \\
    \quad Nominal    & \textbf{95.9} / 92.1 / 83.6 & \textbf{96.5} / 85.7 / 83.0 & \textbf{98.5} / 92.4 / 85.0 & \textbf{98.4} / 93.1 / 79.4 & \textbf{96.7} / 87.6 / 76.9 & \textbf{97.2} / 90.1 / 81.5 \\
    \quad Randomized & \textbf{95.6} / 86.3 / 71.9 & \textbf{96.2} / 78.1 / 69.7 & \textbf{97.9} / 85.9 / 71.0 & \textbf{97.3} / 83.8 / 69.8 & \textbf{96.4} / 81.8 / 66.1 & \textbf{96.7} / 83.1 / 69.7 \\
    \addlinespace[2.5pt]
    \textbf{Platforms} \emph{(step ht.)} & \emph{6.6\,cm} & \emph{7.6\,cm} & \emph{8.1\,cm} & \emph{8.8\,cm} & \emph{9.4\,cm} & \emph{6.6--9.4\,cm} \\
    \quad Nominal    & \textbf{96.7} / 87.1 / 69.1 & \textbf{96.1} / 88.1 / 68.8 & \textbf{96.9} / 89.8 / 64.6 & \textbf{96.5} / 86.1 / 69.5 & \textbf{97.4} / 90.2 / 69.3 & \textbf{96.7} / 88.3 / 68.2 \\
    \quad Randomized & \textbf{96.1} / 79.0 / 55.0 & \textbf{94.6} / 83.3 / 50.9 & \textbf{94.5} / 82.7 / 43.6 & \textbf{93.2} / 83.4 / 48.2 & \textbf{95.6} / 82.7 / 50.9 & \textbf{94.8} / 82.3 / 49.6 \\
    \addlinespace[2.5pt]
    \textbf{Boxes} \emph{(obstacle ht.)} & \emph{$\pm$10.0\,cm} & \emph{$\pm$11.5\,cm} & \emph{$\pm$12.0\,cm} & \emph{$\pm$13.5\,cm} & \emph{$\pm$14.5\,cm} & \emph{$\pm$10.0--14.5\,cm} \\
    \quad Nominal    & \textbf{97.6} / 92.2 / 66.8 & \textbf{95.8} / 88.7 / 79.8 & \textbf{94.8} / 85.8 / 57.0 & \textbf{93.3} / 79.9 / 44.4 & \textbf{96.7} / 87.2 / 60.7 & \textbf{95.6} / 86.7 / 61.4 \\
    \quad Randomized & \textbf{96.5} / 83.5 / 44.1 & \textbf{95.5} / 82.1 / 58.9 & \textbf{93.4} / 76.4 / 38.1 & \textbf{92.5} / 75.1 / 31.6 & \textbf{95.8} / 79.4 / 40.9 & \textbf{94.7} / 79.3 / 42.4 \\
    \addlinespace[2.5pt]
    \textbf{Stairs up} \emph{(riser)} & \emph{15.1\,cm} & \emph{16.5\,cm} & \emph{17.0\,cm} & \emph{18.4\,cm} & \emph{19.5\,cm} & \emph{15.1--19.5\,cm} \\
    \quad Nominal    & \textbf{95.3} / 88.2 / 16.8 & \textbf{93.5} / 85.6 / 20.3 & \textbf{91.9} / 84.6 / 18.3 & \textbf{89.7} / 79.7 / 19.0 & \textbf{92.6} / 83.7 / 19.0 & \textbf{92.5} / 84.3 / 18.7 \\
    \quad Randomized & \textbf{92.6} / 77.9 / 12.9 & \textbf{90.6} / 78.8 / 14.7 & \textbf{89.5} / 77.5 / 12.6 & \textbf{85.2} / 72.0 / 15.3 & \textbf{89.0} / 76.6 / 15.2 & \textbf{89.3} / 76.5 / 14.1 \\
    \addlinespace[2.5pt]
    \textbf{Stairs down} \emph{(riser)} & \emph{15.0\,cm} & \emph{16.6\,cm} & \emph{17.0\,cm} & \emph{18.4\,cm} & \emph{19.3\,cm} & \emph{15.0--19.3\,cm} \\
    \quad Nominal    & \textbf{92.8} / 83.9 / 38.6 & \textbf{90.6} / 82.5 / 34.7 & \textbf{92.9} / 86.9 / 35.6 & \textbf{88.0} / 81.9 / 28.0 & \textbf{92.5} / 84.1 / 29.6 & \textbf{91.4} / 83.9 / 33.4 \\
    \quad Randomized & \textbf{91.3} / 77.0 / 24.6 & \textbf{86.0} / 75.5 / 17.5 & \textbf{90.5} / 79.5 / 23.7 & \textbf{86.4} / 72.3 / 20.8 & \textbf{88.2} / 76.9 / 20.7 & \textbf{88.5} / 76.3 / 21.5 \\
    \bottomrule
  \end{tabular*}
  \tablenote{Success rates (\%) are Ours / P-BFM / SuperMimic across 1{,}804 paired LaFAN trials per family
  (Table~\ref{tab:dr}); the highest success rate in each entry is \textbf{bolded}. Each family header reports the exact
  physical geometry of the five evaluated tiles (generator rows 5--9, corresponding to difficulty levels 6--10, for non-flat families):
  peak-to-peak height for Rough, ramp incline for Slopes, platform step height for Platforms, obstacle half-height for
  Boxes, and step riser height for Stairs. Flat ground has 0\,cm relief and is split into five tile groups.}
\end{table*}

\begin{table*}[!p]
  \centering
  \caption{Detailed tracking metrics across all paired trials.}
  \label{tab:full}
  \footnotesize
  \setlength{\tabcolsep}{0pt}
  \renewcommand{\arraystretch}{0.96}
  \setlength{\aboverulesep}{2pt}
  \setlength{\belowrulesep}{2pt}
  \begin{tabular*}{\textwidth}{@{\extracolsep{\fill}}lcccc@{}}
    \toprule
    Metric & Ours & P-BFM & SuperMimic & Paired difference \\
    \midrule
    \multicolumn{5}{@{}l}{\textbf{LaFAN} (12{,}628 paired trials)} \\
    \addlinespace[1.5pt]
    \multicolumn{5}{@{}l}{\emph{Success}} \\
    Success (\%) $\uparrow$ & \textbf{95.6} & 87.7 & 62.8 & $+7.9 \pm 0.5$ \\
    Falls (\%) $\downarrow$ & \textbf{0.7} & 2.2 & 26.8 & $-1.5 \pm 0.3$ \\
    Locally tracked frames (\%) $\uparrow$ & \textbf{99.1} & 98.0 & 84.4 & $+1.1 \pm 0.1$ \\
    \addlinespace[2pt]
    \multicolumn{5}{@{}l}{\emph{Pose}} \\
    Joint error (rad) $\downarrow$ & \textbf{0.101 $\pm$ 0.029} & 0.115 $\pm$ 0.042 & 0.161 $\pm$ 0.097 & $-0.01413 \pm 0.00051$ \\
    Joint velocity error (rad/s) $\downarrow$ & \textbf{0.68 $\pm$ 0.27} & 0.85 $\pm$ 0.37 & 1.25 $\pm$ 1.0 & $-0.1666 \pm 0.0029$ \\
    MPJPE-L, root-relative (mm) $\downarrow$ & \textbf{44.2 $\pm$ 23} & 62.3 $\pm$ 33 & 103.9 $\pm$ 108 & $-18.1 \pm 0.4$ \\
    MPJPE, heading frame (mm) $\downarrow$ & \textbf{37.2 $\pm$ 20} & 55.7 $\pm$ 28 & 101.6 $\pm$ 105 & $-18.4 \pm 0.3$ \\
    Hand error (mm) $\downarrow$ & \textbf{43.4 $\pm$ 19} & 65.1 $\pm$ 33 & 97.0 $\pm$ 85 & $-21.6 \pm 0.4$ \\
    Foot error (mm) $\downarrow$ & \textbf{76.9 $\pm$ 46} & 117.7 $\pm$ 53 & 190.3 $\pm$ 191 & $-40.8 \pm 0.8$ \\
    Global MPJPE (mm) $\downarrow$ & \textbf{370 $\pm$ 353} & 546 $\pm$ 404 & 852 $\pm$ 1026 & $-176 \pm 4$ \\
    $E_{\text{vel}}$ (mm/frame) $\downarrow$ & \textbf{6.54 $\pm$ 3.4} & 9.58 $\pm$ 4.7 & 13.04 $\pm$ 12 & $-3.03 \pm 0.04$ \\
    $E_{\text{acc}}$ (mm/frame$^2$) $\downarrow$ & \textbf{2.31 $\pm$ 1.2} & 2.77 $\pm$ 1.4 & 4.39 $\pm$ 3.7 & $-0.46 \pm 0.01$ \\
    Pelvis height error (cm) $\downarrow$ & \textbf{2.31 $\pm$ 1.5} & 2.91 $\pm$ 2.3 & 7.43 $\pm$ 10 & $-0.60 \pm 0.03$ \\
    Pelvis tilt error ($^\circ$) $\downarrow$ & \textbf{2.97 $\pm$ 2.8} & 5.22 $\pm$ 4.4 & 14.25 $\pm$ 19 & $-2.26 \pm 0.06$ \\
    Torso tilt error ($^\circ$) $\downarrow$ & \textbf{2.63 $\pm$ 2.6} & 6.54 $\pm$ 4.6 & 18.35 $\pm$ 22 & $-3.91 \pm 0.06$ \\
    \addlinespace[2pt]
    \multicolumn{5}{@{}l}{\emph{Root motion}} \\
    Velocity error (m/s) $\downarrow$ & \textbf{0.153 $\pm$ 0.10} & 0.258 $\pm$ 0.13 & 0.415 $\pm$ 0.39 & $-0.105 \pm 0.001$ \\
    Forward velocity error (m/s) $\downarrow$ & \textbf{0.121 $\pm$ 0.094} & 0.176 $\pm$ 0.11 & 0.294 $\pm$ 0.32 & $-0.055 \pm 0.001$ \\
    Lateral velocity error (m/s) $\downarrow$ & \textbf{0.107 $\pm$ 0.069} & 0.144 $\pm$ 0.070 & 0.244 $\pm$ 0.21 & $-0.038 \pm 0.001$ \\
    Final drift (m) $\downarrow$ & \textbf{0.537 $\pm$ 0.54} & 0.815 $\pm$ 0.65 & 1.547 $\pm$ 1.9 & $-0.277 \pm 0.009$ \\
    Drift per meter $\downarrow$ & \textbf{0.107 $\pm$ 0.11} & 0.164 $\pm$ 0.14 & 0.259 $\pm$ 0.31 & $-0.057 \pm 0.002$ \\
    \addlinespace[2pt]
    \multicolumn{5}{@{}l}{\emph{Contact}} \\
    Contact agreement $\uparrow$ & \textbf{0.796 $\pm$ 0.096} & 0.720 $\pm$ 0.083 & 0.717 $\pm$ 0.12 & $+0.076 \pm 0.001$ \\
    Touchdown ratio (1 is best) & \textbf{1.57 $\pm$ 1.3} & 2.09 $\pm$ 1.5 & 2.91 $\pm$ 2.3 & $-0.52 \pm 0.03$ \\
    \midrule[0.85pt]
    \multicolumn{5}{@{}l}{\textbf{BONES-SEED} (77{,}098 paired trials)} \\
    \addlinespace[1.5pt]
    \multicolumn{5}{@{}l}{\emph{Success}} \\
    Success (\%) $\uparrow$ & \textbf{98.1} & 97.3 & 87.7 & $+0.78 \pm 0.10$ \\
    Falls (\%) $\downarrow$ & \textbf{0.2} & \textbf{0.2} & 7.8 & $-0.02 \pm 0.04$ \\
    Locally tracked frames (\%) $\uparrow$ & \textbf{99.6} & 99.5 & 95.5 & $+0.16 \pm 0.02$ \\
    \addlinespace[2pt]
    \multicolumn{5}{@{}l}{\emph{Pose}} \\
    Joint error (rad) $\downarrow$ & \textbf{0.094 $\pm$ 0.031} & 0.116 $\pm$ 0.041 & 0.141 $\pm$ 0.065 & $-0.02216 \pm 0.00020$ \\
    Joint velocity error (rad/s) $\downarrow$ & \textbf{0.42 $\pm$ 0.31} & 0.52 $\pm$ 0.37 & 0.63 $\pm$ 0.68 & $-0.0922 \pm 0.0009$ \\
    MPJPE-L, root-relative (mm) $\downarrow$ & \textbf{40.6 $\pm$ 19} & 48.5 $\pm$ 20 & 58.6 $\pm$ 60 & $-7.9 \pm 0.1$ \\
    MPJPE, heading frame (mm) $\downarrow$ & \textbf{36.2 $\pm$ 17} & 43.7 $\pm$ 18 & 57.5 $\pm$ 59 & $-7.5 \pm 0.1$ \\
    Hand error (mm) $\downarrow$ & \textbf{52.3 $\pm$ 30} & 63.8 $\pm$ 32 & 75.1 $\pm$ 53 & $-11.5 \pm 0.1$ \\
    Foot error (mm) $\downarrow$ & \textbf{61.0 $\pm$ 34} & 76.8 $\pm$ 37 & 94.8 $\pm$ 113 & $-15.8 \pm 0.2$ \\
    Global MPJPE (mm) $\downarrow$ & \textbf{219 $\pm$ 276} & 324 $\pm$ 357 & 417 $\pm$ 545 & $-105 \pm 1$ \\
    $E_{\text{vel}}$ (mm/frame) $\downarrow$ & \textbf{3.72 $\pm$ 3.0} & 5.10 $\pm$ 3.8 & 6.43 $\pm$ 7.1 & $-1.38 \pm 0.01$ \\
    $E_{\text{acc}}$ (mm/frame$^2$) $\downarrow$ & \textbf{1.15 $\pm$ 1.0} & 1.42 $\pm$ 1.1 & 1.95 $\pm$ 2.5 & $-0.277 \pm 0.002$ \\
    Pelvis height error (cm) $\downarrow$ & \textbf{1.32 $\pm$ 1.5} & 1.54 $\pm$ 1.6 & 3.01 $\pm$ 6.0 & $-0.22 \pm 0.01$ \\
    Pelvis tilt error ($^\circ$) $\downarrow$ & \textbf{3.23 $\pm$ 2.4} & 3.59 $\pm$ 2.5 & 6.00 $\pm$ 11 & $-0.36 \pm 0.01$ \\
    Torso tilt error ($^\circ$) $\downarrow$ & \textbf{4.00 $\pm$ 3.1} & 5.61 $\pm$ 3.7 & 10.02 $\pm$ 13 & $-1.61 \pm 0.02$ \\
    \addlinespace[2pt]
    \multicolumn{5}{@{}l}{\emph{Root motion}} \\
    Velocity error (m/s) $\downarrow$ & \textbf{0.096 $\pm$ 0.085} & 0.150 $\pm$ 0.11 & 0.212 $\pm$ 0.22 & $-0.0544 \pm 0.0004$ \\
    Forward velocity error (m/s) $\downarrow$ & \textbf{0.069 $\pm$ 0.072} & 0.098 $\pm$ 0.086 & 0.146 $\pm$ 0.17 & $-0.0285 \pm 0.0003$ \\
    Lateral velocity error (m/s) $\downarrow$ & \textbf{0.059 $\pm$ 0.057} & 0.089 $\pm$ 0.071 & 0.127 $\pm$ 0.14 & $-0.0307 \pm 0.0003$ \\
    Final drift (m) $\downarrow$ & \textbf{0.364 $\pm$ 0.53} & 0.549 $\pm$ 0.70 & 0.802 $\pm$ 1.1 & $-0.185 \pm 0.003$ \\
    Drift per meter $\downarrow$ & \textbf{0.212 $\pm$ 0.18} & 0.302 $\pm$ 0.22 & 0.452 $\pm$ 0.47 & $-0.090 \pm 0.002$ \\
    \addlinespace[2pt]
    \multicolumn{5}{@{}l}{\emph{Contact}} \\
    Contact agreement $\uparrow$ & \textbf{0.898 $\pm$ 0.10} & 0.803 $\pm$ 0.12 & 0.838 $\pm$ 0.14 & $+0.095 \pm 0.001$ \\
    Touchdown ratio (1 is best) & \textbf{1.62 $\pm$ 1.7} & 3.78 $\pm$ 4.0 & 3.73 $\pm$ 3.7 & $-2.16 \pm 0.03$ \\
    \bottomrule
  \end{tabular*}
  \tablenote{The paired difference is Ours minus P-BFM, reported with its 95\,\% confidence interval half-width.
  Policy columns give trial means and, where shown, standard deviations. Bold: best value, including
  ties. Ours is significantly better than both other policies at 95\,\% confidence in every row, except for falls against P-BFM on BONES-SEED.}
\end{table*}

\end{document}